%% file: main.tex
\PassOptionsToPackage{hypertexnames=false}{hyperref}
\documentclass[11pt, a4paper, logo, copyright, nonumbering]{deepseek}
\usepackage[authoryear, sort&compress, round]{natbib}
\usepackage{dblfloatfix}
\usepackage{ulem}
\usepackage{caption}
\usepackage{dramatist}
\usepackage{xspace}
\usepackage{pifont}
\usepackage{multirow}
\usepackage{tcolorbox}
\usepackage{xltabular}
\usepackage{longtable}
\usepackage{hyperref}
\usepackage{amsfonts}
\usepackage{amsmath}
\usepackage{amssymb}
\usepackage{lineno}

\usepackage[bottom]{footmisc}

\usepackage{CJKutf8}
\usepackage{subfigure}
\usepackage{setspace}

\usepackage{enumitem}

\makeatletter
\def\@BTrule[#1]{%
  \ifx\longtable\undefined
    \let\@BTswitch\@BTnormal
  \else\ifx\hline\LT@hline
    \nobreak
    \let\@BTswitch\@BLTrule
  \else
     \let\@BTswitch\@BTnormal
  \fi\fi
  \global\@thisrulewidth=#1\relax
  \ifnum\@thisruleclass=\tw@\vskip\@aboverulesep\else
  \ifnum\@lastruleclass=\z@\vskip\@aboverulesep\else
  \ifnum\@lastruleclass=\@ne\vskip\doublerulesep\fi\fi\fi
  \@BTswitch}
\makeatother

\addto\extrasenglish{
}

 {\begin{list}{}%
         {\setlength{\leftmargin}{#1}}%
         \item[]%
 }
 {\end{list}}
 
\reportnumber{001} 
\renewcommand{\today}{}

\usepackage{bm,bbm,float,wrapfig,flafter,etoc}
\usepackage{etoolbox}
\ifdefined\pdfrunninglinkoff
  \makeatletter
  \patchcmd{\@outputpage}{\box\@tempboxa\vskip\headsep}
    {\pdfrunninglinkoff\box\@tempboxa\pdfrunninglinkon\vskip\headsep}
    {}{\PackageWarning{TetraBack}{Header link guard unavailable}}
  \patchcmd{\@outputpage}{\hb@xt@\textwidth{\@thefoot}}
    {\pdfrunninglinkoff\hb@xt@\textwidth{\@thefoot}\pdfrunninglinkon}
    {}{\PackageWarning{TetraBack}{Footer link reset unavailable}}
  \makeatother
\fi

\input{common}

\newcommand{\ourname}{TetraBack\xspace}

\title{\centering
  \ourname: Identifying and Correcting Optimization Bias \\
  in Microscaled 4-bit Training}
\renewcommand{\Affilfont}{\bfseries\fontsize{10}{15}\selectfont\centering}
\makeatletter
\renewcommand{\AB@affilsepx}{, \protect\Affilfont}
\makeatother
\author[1,2]{Yuxiang~Chen}
\author[1]{Pengle~Zhang}
\author[1]{Weiyu~Huang}
\author[2]{Damai~Dai}
\author[2]{\authorcr Zhenda~Xie}
\author[2]{Wei~Zhang}
\author[1,*]{Jianfei~Chen}
\author[2,*]{Yixuan~Wei}

\affil[1]{Tsinghua University}
\affil[2]{DeepSeek-AI\protect\par
  \normalfont\ttfamily\fontsize{9}{11}\selectfont
  \protect\shortstack[c]{chenyuxi22@mails.tsinghua.edu.cn,
  jianfeic@tsinghua.edu.cn, \protect\cr
  weiyx@deepseek.com}}
\correspondingauthor{Corresponding authors}

\input{sections/00-abstract}

\begin{document}
\begin{CJK*}{UTF8}{gbsn}
\maketitle

\input{sections/01-intro}
\input{sections/02-background}
\input{sections/03-problem}
\input{sections/04-solution}

\input{sections/05-experiment}

\input{sections/06-analysis}

\input{sections/related-work}

\section{Conclusion and Limitations}
In this work, we identify an unexpected optimization problem in
W4A4 training: activation magnitudes and Pre-FFN Norm weights
progressively rise above the activation-unquantized baseline, leading to a suboptimal trajectory.
We trace this to the standard matrix-wise STE, which omits the gradient contribution from the input-dependent shared scale.
We therefore propose {\ourname} to restore the missing gradient path, which resolves the optimization bias and improves training with no inference overhead. We validate \ourname across architectures and scales.

\vspace{-3pt}
This work highlights a previously overlooked issue: quantization affects training
not only through forward quantization error but also through backward optimization bias.
When such a quantizer lies on an intermediate activation path, omitting the
shared-scale gradient can introduce a small systematic bias that
accumulates over training, \emph{even when training appears stable}.
Our findings suggest that this backward path should be carefully considered
when designing training algorithms with microscaling quantization.

\vspace{-3pt}
Joint system design and optimization analysis under further reduced precision for backward computation and communication, as well as alternative correction and surrogate designs, are left for future work.

\bibliography{references}

\newpage
\appendix
\input{sections/appendix_main}

\end{CJK*}
\end{document}

%% file: common.tex
\definecolor{termcontrast}{HTML}{15567F}
\usepackage{ifthen}

\newif\ifdebug
\debugfalse

\newcommand{\vect}[1]{\boldsymbol{\mathbf{#1}}}

\newcommand{\gammav}{\boldsymbol{\gamma}}

\newcommand{\xv}{\vect x}

\newcommand{\Gv}{\vect G}

\newcommand{\Wv}{\vect W}
\newcommand{\Xv}{\vect X}
\newcommand{\Yv}{\vect Y}

\newcommand{\Lc}{\mathcal L}

\makeatletter
\newtheorem*{rep@theorem}{\rep@title}
\newcommand{\newreptheorem}[2]{%
	\newenvironment{rep#1}[1]{%
		\def\rep@title{#2 \ref{##1}}%
		\begin{rep@theorem}}%
		{\end{rep@theorem}}}
\makeatother

%% file: sections/00-abstract.tex
\begin{abstract}
Microscaled 4-bit weight and activation quantization 
(W4A4) 
accelerates LLM inference, but maintaining accuracy at such low precision remains challenging.
Activation quantization is a major source of this degradation,
yet its effects on training dynamics remain underexplored.
In this work, we show that this accuracy gap stems partly from 
optimization bias
in the backward approximation, rather than solely from the limitations of low-bit representation.
We consistently observe sustained growth in activation magnitudes
and Pre-FFN RMSNorm weights during standard MXFP4 W4A4
quantization-aware training (QAT), a pattern that impairs
optimization and 
is absent when activations remain unquantized.
We trace this behavior to the conventional 
straight-through estimator (STE) 
used for 
activation quantization, 
which ignores the gradient contribution from each group's scale 
and biases gradients 
reaching the preceding RMSNorm.
We
propose \textbf{\ourname} to restore this missing 
gradient 
contribution 
without modifying forward computation.
Our method curbs the abnormal growth of activation magnitudes and RMSNorm weights, 
consistently improves performance across 3B--94B MoE models, and reduces the loss gap induced by activation quantization
by up to \textbf{41\%}.
\end{abstract}

%% file: sections/01-intro.tex
\section{Introduction}

Growing hardware support for microscaled 4-bit formats, including
MXFP4~\citep{microscaling2023,amdmi350}, HiF4~\citep{HiF4_2026},
and NVFP4~\citep{nvfp4format}, creates new opportunities for efficient
large language model (LLM) inference.
However, reducing numerical precision to four bits can substantially
degrade model accuracy, limiting these benefits in practice.
To mitigate this accuracy loss, quantization-aware training
(QAT)~\citep{jacob2018qat} incorporates quantization into training,
allowing models to adapt to quantization errors before deployment.
For example, gpt-oss~\citep{gptoss} incorporates MXFP4 quantization
of its mixture-of-experts weights during post-training and can reduce storage and memory bandwidth
requirements. Nonetheless, fully realizing the acceleration potential of native
4-bit $\times$ 4-bit matrix multiplication requires quantizing
activations to four bits as well.

  \begin{figure}[t]
    \centering
    \input{figures/tex/teaser_3b}
  \end{figure}
  
In practice, this transition introduces additional quantization errors
that can substantially degrade accuracy even with
QAT~\citep{qatscaling,tetrajetv2}.
To address this challenge, prior work has largely focused on improving
forward representations through outlier
compensation~\citep{wangfp4,dissectingoutliers},
rotations~\citep{quarot,spinquant}, and selective higher-precision
computation~\citep{tetrajetv2}.
Despite these advances, a substantial performance gap remains
relative to training with higher-precision
activations~\citep{qatscaling,tetrajetv2}.
Moreover, online transformations and auxiliary compensation paths
can introduce additional computation or complexity at inference time.
These limitations motivate us to examine how activation quantization
affects the course of training, seeking accuracy improvements
without adding inference computation.

To understand the remaining performance gap in Transformer-based MoE LLMs~\citep{vaswani2017attention,shazeer2017_moe}, 
we track internal model
statistics during MXFP4 W4A4 training. We apply W4A4 quantization only to the routed-expert FFNs while using higher-precision backward computation (BF16~\citep{kalamkar2019studybfloat16deeplearning} or MXFP8).
This investigation reveals an unexpected pattern: activation magnitudes
and Pre-FFN RMSNorm~\citep{NEURIPS2019_1e8a1942_RMSNorm} weights grow persistently, diverging from their
trajectories without activation quantization.
In particular, MoE output magnitudes reach approximately $7\times$
those of the activation-unquantized baseline by the end of
training (Fig.~\ref{fig:teaser-3b}(a)),
whereas weight quantization alone has little effect on these dynamics.
Controlled ablations with BF16 backward computation show that this
growth is harmful, as constraining RMSNorm weights improves W4A4
training but provides little benefit when activations remain unquantized (Sec.~\ref{sec:sec_background_and_problem}).
Alongside this drift, the relative training-loss gap to W4A16
widens from 0.10\% at the end of warmup to 0.97\% by the end of training (Fig.~\ref{fig:teaser-3b}(b)),
raising concerns about the effects of activation quantization
over longer training horizons.

  \begin{figure}[t]
    \centering
    \input{figures/tex/intro_recovery}
  \end{figure}

We identify the cause of this harmful drift as a missing gradient
contribution in the conventional straight-through estimator (STE)
for microscaled activation quantization.
Existing MXFP4/NVFP4 training implementations~\citep{nvfp4training,cim2026pretraininglargelanguagemodels_mxfp4_amd,tetrajetv2,quartetii} commonly apply a
matrix-wise STE,
$\frac{\partial \Lc}{\partial \Xv}
\approx \frac{\partial \Lc}{\partial Q(\Xv)}$,
where $Q(\cdot)$ denotes the quantizer.
This STE passes gradients directly through the quantizer, approximating the quantizer’s Jacobian as the identity matrix.
However, the activation with the largest absolute value in each group 
determines the scale used to quantize the entire group. 
The matrix-wise STE \emph{ignores} the gradient contributions 
from all group elements through this shared scale.
This gradient bias propagates upstream, increasing Pre-FFN RMSNorm
weights and activation magnitudes.

To address this gradient bias, we introduce \textbf{\ourname}, a backward correction
that restores the missing scale-dependent gradient contribution
while leaving the forward MXFP4 computation unchanged.
Our method curbs the abnormal growth in Pre-FFN RMSNorm weights
and activation magnitudes, bringing their training trajectories
closer to those observed without activation quantization.
Across model sizes, this correction consistently reduces training
loss and recovers up to \textbf{41\%} of the loss gap induced by
activation quantization, without adding inference overhead. 

Our main contributions are summarized below:

\begin{itemize}[leftmargin=1.5em, topsep=0pt, itemsep=4pt]
\item \textbf{Identifying the optimization bias.} We uncover a previously overlooked Norm and activation drift in microscaled W4A4 training and attribute this drastic model-level behavior to a subtle missing gradient path in activation-microscaling backpropagation.

\item \textbf{\ourname.} We introduce a simple group-wise correction that restores the omitted shared-scale gradient contribution, which suppresses the abnormal optimization drift and improves W4A4 training without changing the forward computation or adding inference overhead.

\item \textbf{Validation at scale.} 
We validate \ourname across $3$B--$94$B MoE models adapted from
DeepSeek-V4~\citep{deepseekai2026deepseekv4highlyefficientmilliontoken} and DeepSeek-V4.1-Flash~\citep{deepseekai2026deepseekv41flashpushinglimitskv} architectures.
It consistently improves MXFP4 W4A4 training, recovering up to
$\mathbf{41\%}$ of the train-loss gap to W4A8.
W4A4 with \ourname even reaches downstream
performance comparable to W8A8 on MoE-$94$B (Fig.~\ref{fig:intro-recovery}).
\ourname also effectively extends to NVFP4 and improves W4A4 training on some other dense and MoE architectures (Sec.~\ref{sec:experiments}).
\end{itemize}

%% file: figures/tex/teaser_3b.tex
  \includegraphics[width=\linewidth]{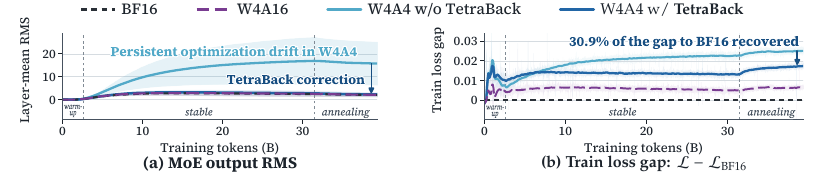}
\caption{
    \textbf{\ourname} corrects W4A4 optimization bias
    on MoE-3B, adapted from DeepSeek-V4.}
\label{fig:teaser-3b}

%% file: figures/tex/intro_recovery.tex
\includegraphics[width=.98\linewidth]{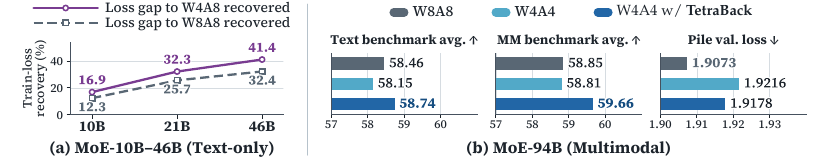}
\caption{%
    \textbf{(a)} Training-loss recovery relative to W4A8 or W8A8 is
    $100\%\times\nobreak
    \frac{\mathcal{L}_{\mathrm{W4A4}}-\mathcal{L}_{\mathrm{W4A4}}^{\mathrm{TetraBack}}}
         {\mathcal{L}_{\mathrm{W4A4}}-\mathcal{L}_{\mathrm{ref}}}$.
    \textbf{(b)}~\mbox{MoE-94B} text and MM benchmark averages
    and Pile validation loss~(Sec.~\ref{sec:experiments}).}
\label{fig:intro-recovery}

%% file: sections/02-background.tex
\section{The Optimization Problem in Microscaled W4A4 Training}
\label{sec:sec_background_and_problem}

\paragraph{Standard microscaled W4A4 QAT.}
In this work, we train Mixture-of-Experts (MoE)~\citep{shazeer2017_moe} language models, and quantize the two linear projections of each routed FFN using MXFP4~\citep{microscaling2023} for both weights and activations (W4A4). W4A16 applies the same MXFP4 weight quantization while keeping the corresponding activations in high precision.

Following standard QAT recipes, quantization is applied in the forward pass,
while in the backward, the gradient for the non-differentiable quantizer is estimated by 
a matrix-wise identity straight-through estimator (STE)~\citep{bengio2013estimating}.
For an activation matrix $\Xv$ and its MXFP4 quantized-dequantized counterpart
$Q(\Xv)$, the standard matrix-wise STE is
\begin{equation}
    \frac{\partial \Lc}{\partial \Xv}
    \approx
    \frac{\partial \Lc}{\partial Q(\Xv)}.
    \label{eq:standard_matrix_wise_ste}
\end{equation}
Since we adopt the truncation-free scaling of TetraJet~\citep{tetrajet}, no clipping mask is needed for this STE. This natural estimation is commonly adopted for activation and weight quantization in modern FP4 training recipes \citep{nvfp4training,tetrajetv2,quartetii,cim2026pretraininglargelanguagemodels_mxfp4_amd}. 
In this work, we keep the backward in BF16 throughout diagnostic experiments to exclude additional errors from low-precision backward computation.
Details of the MXFP4 are provided in App.~\ref{app:mxfp4_details}.
We use the root-mean-square (RMS) to directly compare tensor magnitudes. For a vector $\xv\in\mathbb{R}^{d}$ and a matrix $\Xv\in\mathbb{R}^{m\times n}$, we define
\[
\operatorname{RMS}(\xv)
=
\frac{\|\mathbf{x}\|_2}{\sqrt{d}}
=
\sqrt{\frac{1}{d}\sum_{i=1}^{d}x_i^2},
\qquad
\operatorname{RMS}(\Xv)
=
\frac{\|\mathbf{X}\|_F}{\sqrt{mn}}
=
\sqrt{\frac{1}{mn}\sum_{i=1}^{m}\sum_{j=1}^{n}X_{ij}^2}.
\]

%% file: sections/03-problem.tex
\paragraph{Activation quantization induces a persistent magnitude elevation.}
Although the weight-only MXFP4 quantization introduces only a modest training degradation (W4A16 in Fig.~\ref{fig:teaser-3b}(b)), the activation quantization substantially enlarges the loss gap (W4A4 in Fig.~\ref{fig:teaser-3b}(b)).

Surprisingly, we observe {a previously overlooked optimization behavior}:
Introducing MXFP4 activation quantization substantially alters the evolution of activation magnitudes inside the model (Fig.~\ref{fig:teaser-3b}(a)).
As training progresses, the MoE output magnitudes under W4A4 become increasingly larger than those under W4A16 and W16A16 (BF16).
The gap keeps widening over the course of training, and the MoE output RMS under W4A4 reaches approximately $\mathbf{7\times}$ that under W4A16.

Notably, this behavior is \emph{specific to activation quantization}.
With MXFP4 weight-only quantization, W4A16 training remains close to BF16 in the activation trajectories.
Thus, MXFP4 activation quantization not only introduces forward representation error, but also gradually drives the model toward a different optimization trajectory.

\Needspace{14\baselineskip}
\newcommand{\normTextWidth}{0.53}
\newcommand{\normPlotWidth}{0.42}
\noindent
\begin{minipage}[t]{\normTextWidth\linewidth}
  \vspace{0pt}
    \paragraph{The Norm weight divergence is localized before quantized FFN layers.} 
    We next locate which persistent model parameters follow this altered
    trajectory.
    Fig.~\ref{fig:norm-confirm-problem} compares the RMSNorm modules preceding attention (Pre-Attention Norm) and FFN blocks (Pre-FFN Norm).
    The Pre-Attention Norm weights evolve similarly under BF16, W4A16, and W4A4.
    In contrast, the Pre-FFN Norm weights diverge strongly under W4A4. 
    That is, the optimization drift is concentrated 
    immediately at the RMSNorms preceding the quantized FFN layers.
    The contrast between Pre-FFN and Pre-Attention Norms is consistent with our setup, which quantizes routed-FFN activations but leaves attention projections~in~higher~precision. 
    
\end{minipage}\hfill%
\begin{minipage}[t]{\normPlotWidth\linewidth}
  \vspace{0pt}\centering
  \captionsetup{type=figure}
  \includegraphics[width=0.93\linewidth]{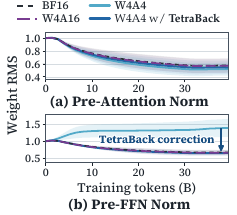}%
  \caption{RMS of Norm weights in MoE-3B (layer mean $\pm$ SD).}
  \label{fig:norm-confirm-problem}
\end{minipage}

\input{figures/tex/norm_problem_intervention}
\paragraph{The enlarged Norm scale is a \textit{harmful} optimization outcome.}
To test whether this scale elevation {causally contributes} to the suboptimal outcome rather than merely accompanying the degradation, we intervene on the RMSNorm weight \(\gammav_i\) preceding each MoE layer $i$ throughout training in three different ways: 
\textbf{(1) Removing} learnable channel-wise scaling from the Pre-FFN Norm (w/o $\gammav_i$) by fixing
    $
        \gammav_i = \mathbf{1},
    $
\textbf{(2) Fixing} the Pre-FFN Norm weight scale ($\text{RMS}= 1$) after each optimizer update, and
\textbf{(3) Matching} the Pre-FFN Norm weight scale to that of the final W4A16 checkpoint ($\text{RMS}=\text{RMS}_{\rm W4A16}$) for each layer.

Their effect on the training loss is shown in Fig.~\ref{fig:norm-intervention}. Strikingly, the Norm constraints provide \textit{little benefit} for W4A16 and can even
hurt training. \textbf{In contrast, all three interventions improve W4A4 training}. 
This contrast shows that the learned enlarged Norm scale is a \emph{suboptimal} outcome of W4A4 optimization that directly contributes to the degradation. 

We use these interventions as \textit{causal diagnostics}.
Directly constraining Norms may mitigate this symptom but does
not address the underlying optimization bias.
In the next section, we uncover the \textit{root cause} of this
drift by revisiting the backward pass of the microscaling
quantizer and propose a simple and efficient correction.

%% file: figures/tex/norm_problem_intervention.tex
\begin{figure}[t]
  \centering
  \begin{minipage}[t]{\linewidth}
    \vspace{0pt}\centering
    \includegraphics[width=\linewidth]{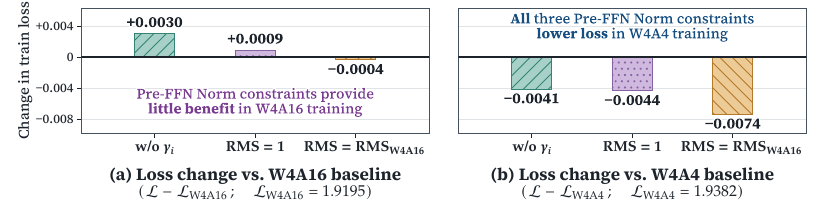}
    \caption{%
      Loss changes under Pre-FFN Norm constraints relative to the
      W4A16~(a) and W4A4~(b) baselines.
      Improvements indicate \textbf{suboptimal} learned
      Norm scales in W4A4 training (MoE-3B).%
    }
    \label{fig:norm-intervention}
  \end{minipage}
\end{figure}

%% file: sections/04-solution.tex
\section{\ourname: Restoring the Missing Scale-Dependent Gradient}
\label{sec:sec4_solution_tetraBack}

Sec.~\ref{sec:sec_background_and_problem} shows that MXFP4 activation
quantization drives the Norm parameters immediately preceding the quantized
FFNs toward a \emph{suboptimal} optimization trajectory. 
In this section, we show that the problem lies in the \textit{backward} of microscaled activation quantization: 
the shared quantization scale is itself determined by the input activation,
but the conventional STE \emph{does not propagate gradients} through this path. We propose \textbf{\ourname} to solve this problem.

\paragraph{The missing scale-dependent path.}
The conventional matrix-wise STE $\tfrac{\partial \Lc}{\partial \Xv}
\approx
\tfrac{\partial \Lc}{\partial Q(\Xv)}$ in
Eq.~\eqref{eq:standard_matrix_wise_ste} is commonly adopted in the modern MXFP4 / NVFP4 training recipes \citep{cim2026pretraininglargelanguagemodels_mxfp4_amd,nvfp4training,tetrajetv2,quartetii}
and is considered a natural approximation 
when the quantizer is viewed as a single non-differentiable mapping.

However, this matrix-wise STE introduces bias during backpropagation. 
Each MXFP4 group
$\Xv_g$ shares a \textit{scale factor} $S_g$ determined by its \textit{group absolute max} $M_g$ (abs-max).
Consequently, $X_{g,j}$ affects the quantized-dequantized output $\widehat \Xv_g=Q(\Xv_g)$ (App.~\ref{app:mxfp4_details})
through two paths:
\[
    X_{g,j}~
    \longrightarrow~
    \widehat X_{g,j},
    \qquad\text{and}
    \qquad
    X_{g,j}~~
    \longrightarrow~~
    M_g~~
    \longrightarrow~~
    S_g~~
    \longrightarrow~~
    ~~
    \widehat{\Xv}_g=\{\widehat X_{g,i}\}_{i=0}^{31}.
\]
The conventional matrix-wise STE in
Eq.~\eqref{eq:standard_matrix_wise_ste} retains \emph{only the first path} during backpropagation. We later show that this backward bias propagates to the Pre-FFN Norm
weights, systematically biases their gradients, and significantly drives the optimization difference in Sec.~\ref{sec:sec_background_and_problem}.
Therefore, adding the shared-scale dependency  gives our solution, \textbf{\ourname}:
\begin{align}
    \text{\textit{Matrix-wise STE:}}~~
    \frac{\partial \Lc}{\partial X_{g,j}}
    &\approx
    \frac{\partial \Lc}{\partial \widehat X_{g,j}},
    \label{eq:matrix-wise-ste-element-gradient}
    \\
    \text{\textbf{\ourname} \textit{(for activation):}}~~
    \frac{\partial \Lc}{\partial X_{g,j}}
    &\approx
    \frac{\partial \Lc}{\partial \widehat X_{g,j}}
    +
    \underbrace{
    \left[
    \sum_{i=0}^{31}
    \frac{\partial \Lc}{\partial \widehat X_{g,i}}\cdot
    \frac{\partial \widehat X_{g,i}}{\partial S_g}
    \right]\cdot
    \frac{\partial S_g}{\partial M_g}\cdot
    \frac{\partial M_g}{\partial X_{g,j}}
    }_{\text{scale-dependent gradient {\textbf{correction term}}}},
    \label{eq:tetraback-gradient}
\end{align}
Thus, Eq.~\eqref{eq:matrix-wise-ste-element-gradient} omits the gradient path through $S_g$, and Eq.~\eqref{eq:tetraback-gradient} restores it.

\input{figures/tex/ste_and_gradiant_density}
\paragraph{Differentiable surrogate for the microscaling factor.}
As shown in Fig.~\ref{fig:tetraback_scale_surrogate}, the exact scale function $S_g(M_g)$ is a power-of-two staircase function.
For a fixed scale $S_g$, the corresponding abs-max satisfies
$3S_g<M_g\leq6S_g$, where $6$ is the largest finite E2M1 value
and the lower bound is $3$ because the next smaller UE8M0
scale is $S_g/2$.
We use a simple linear surrogate $\widetilde S_g(M_g)
=\tfrac{M_g}{4.5}$ 
passing through the center
$M_g=4.5S_g$ of each scale stair. 
This surrogate is used only in backward; the forward pass remains unchanged.
Alternative surrogate designs are studied in
App.~\ref{sec:app_analysis-surrogate}.

\paragraph{The resulting correction.}
Let $j_g^*:=
    \operatorname*{arg\,max}_{i}|X_{g,i}| $
denote the element that determines the group scale.
Using an identity STE for E2M1 rounding,
and the differentiable surrogate function $\widetilde S_g(M_g)$ for the STE of UE8M0 scale factor, the correction in
Eq.~\eqref{eq:tetraback-gradient} simplifies to
\begin{equation}
\boxed{
\begin{alignedat}{1}
    \frac{\partial\Lc}{\partial X_{g,j}}
    \approx{}&
    \frac{\partial\Lc}{\partial\widehat X_{g,j}}
    +
    \frac{
        \mathbf{1}\{j=j_g^*\}
        \operatorname{sign}(X_{g,j})
        \widetilde S_g'(M_g)
    }{S_g}
    \sum_{i=0}^{31}
    \frac{\partial\Lc}{\partial\widehat X_{g,i}}
    \bigl(\widehat X_{g,i}-X_{g,i}\bigr).
\end{alignedat}
}
\label{eq:tetraback_closed_form}
\end{equation}
The full derivation is provided in
App.~\ref{app:tetraback_derivation}.
The correction has a simple group-wise interpretation.
Its value is determined by a length-32 per-group inner product
$
    \langle
        {\partial \Lc}/{\partial \widehat{\Xv}_g},
        \widehat{\Xv}_g-\Xv_g
    \rangle
$
between the incoming gradient and the quantization residual.
It therefore aggregates how the shared scale affects the entire group, while passing the correction back \textit{sparsely}, {only through the abs-max element} $j_g^*$ that determines that scale.
All other elements retain the matrix-wise STE.

\paragraph{Relation to prior scale-gradient methods.}
LSQ~\citep{Esser2020LEARNED} optimizes a \textit{learnable} per-tensor quantization scale via gradients. 
For \textit{input-dependent} microscaling factors,
\citet{hu2025elucidatingdesignspacefp4} study scale derivatives,
but their element-wise loss-gradient expression omits
cross-element contributions through the shared scale, and they neither identify nor resolve the optimization drift we observe. 
Specifically, their formulation yields a diagonal Jacobian
approximation for $\Xv_g \mapsto \widehat{\Xv}_g$, as in standard STE.
The full per-group chain rule, however, requires aggregating
contributions from \textit{all} output elements $i$ to the
abs-max input element $j_g^*$, as \ourname does in Eq.~\eqref{eq:tetraback_closed_form}.
In our experiments, the diagonal-only correction leaves
substantial Norm drift and yields suboptimal training results (App.~\ref{app:groupwise-backward}).

\input{figures/tex/cross_scale_loss}

\paragraph{Why does this correction resolve the drift?}
To connect this local backward correction to the model-level drift, we
measure the normalized radial component of the Pre-FFN Norm weight gradient computed over the global batch,
$-\langle\nabla_{\gammav}\Lc,\gammav\rangle/\|\gammav\|_2^2$,
where a positive value corresponds to a gradient-descent tendency to \textit{increase} the Norm scale. Also, we use $\log({{\rm RMS}(\gamma_{t+1})}/{{\rm RMS}(\gamma_{t})})$ to measure the actual scale updates of the weight at step $t$ (a 500-step window around $7.5\%$ of MoE-3B training).

As a result, omitting this scale path induces a small systematic shift in the Norm gradient statistic
(Fig.~\ref{fig:gradient-overview-density-side}(a))
and a pronounced shift toward Norm growth in per-step updates
(Fig.~\ref{fig:gradient-overview-density-side}(b)),
while \ourname effectively corrects both shifts.
Together with the recovery of the long-horizon Norm weight and activation trajectories in Figs.~\ref{fig:teaser-3b} and~\ref{fig:norm-confirm-problem}, this shows that
\textbf{\ourname resolves the optimization drift} identified in
Sec.~\ref{sec:sec_background_and_problem}.

\paragraph{Scope.}
We apply \ourname only to activation quantization, 
as the weight-side correction does not further improve training (App.~\ref{app:activation-vs-weight-correction}).
Notably, \ourname modifies only the backward computation; the MXFP4 forward computation is unchanged, and no modification is needed to the inference system.

\input{figures/tex/cross_scale_internal_benchmark}

%% file: figures/tex/ste_and_gradiant_density.tex
\begin{figure}[t]
  \centering
  \begin{minipage}[t]{0.325\linewidth}
    \vspace{0pt}\centering
    \includegraphics[width=0.88\linewidth]{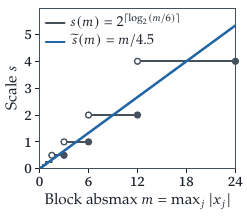}
    \captionof{figure}{The MXFP4 scale and the differentiable surrogate.}
    \label{fig:tetraback_scale_surrogate}
  \end{minipage}\hfill
  \begin{minipage}[t]{0.65\linewidth}
    \vspace{0pt}\centering
    \includegraphics[width=\linewidth]{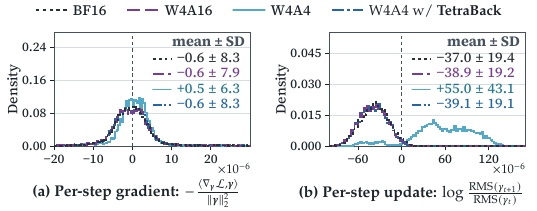}
    \captionof{figure}{In MoE-3B, W4A4 slightly shifts the radial gradient but strongly biases updates. \textbf{\ourname} corrects both shifts.}
    \label{fig:gradient-overview-density-side}
    \end{minipage}
\end{figure}

%% file: figures/tex/cross_scale_loss.tex
\begin{figure}[t]
  \centering
  \includegraphics[width=\linewidth]{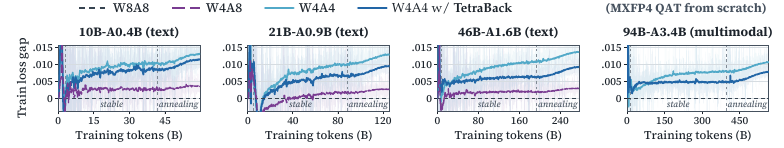}
  \caption{%
    Training-loss gaps to W8A8 across MoE model scales (text-only training for MoE-10B -- 46B; multimodal for MoE-94B).
    \textbf{\ourname} effectively reduces the loss gap of W4A4.
  }
  \label{fig:cross-scale-train-loss}
\end{figure}

%% file: figures/tex/cross_scale_internal_benchmark.tex
\begin{figure}[t]
  \centering

  \newcommand{\wfourPlotWidth}{0.365}
  \newcommand{\wfourTableWidth}{0.615}
  \newcommand{\wfourRowStretch}{1.04}
  \providecommand{\benchcite}[1]{{\color{gray}[cite]}}
  \definecolor{wfourReferenceGray}{HTML}{EFEFEF}
  \definecolor{wfourBaselineBlue}{HTML}{EAF5FB}
  \definecolor{wfourCorrectionBlue}{HTML}{D4EAF7}

  \begin{minipage}[t]{\wfourPlotWidth\linewidth}
    \vspace{1pt}
    \centering
    \includegraphics[width=\linewidth]{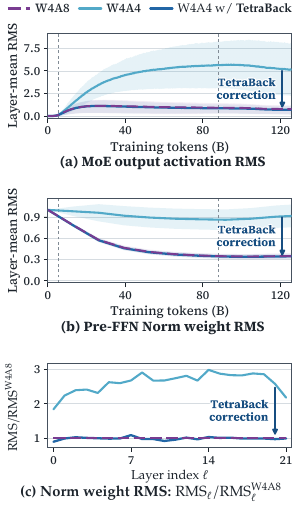}
    \caption{%
    Dynamics of MoE-21B. 
    \textbf{(a)} MoE output RMS.
    \textbf{(b)} Pre-FFN Norm weight RMS.
    \textbf{(c)} Final Norm weight RMS relative to W4A8. Shading shows $\pm1$ layer-wise SD.
    }
    \label{fig:internal-benchmark-pair}
  \end{minipage}\hfill%
  \begin{minipage}[t]{\wfourTableWidth\linewidth}
    \vspace{0pt}
    \centering
    \captionof{table}{%
      Base-model evaluation of the MoE-94B training.
      Best scores are \textbf{bold}; second-bests are \underline{underlined}.
    }
    \label{tab:94b-public-benchmarks}

    \setlength{\tabcolsep}{2.85pt}
    \renewcommand{\arraystretch}{\wfourRowStretch}
    \begingroup\fontsize{8.4}{9.86}\selectfont
    \begin{tabularx}{\linewidth}{
      @{}
      >{\raggedright\arraybackslash}X
      >{\columncolor{wfourReferenceGray}}c
      >{\columncolor{wfourBaselineBlue}}c
      >{\columncolor{wfourCorrectionBlue}[\tabcolsep][-1pt]%
        \hspace*{-3pt}}c<{\hspace*{1pt}}
      @{}
    }
      \toprule
      Benchmark
        & \shortstack{\textbf{W8A8}\\[-1pt](MXFP8)}
        & \shortstack{\textbf{W4A4}\\[-1pt](MXFP4)}
        & \shortstack{\textbf{W4A4} (MXFP4)\\[-2pt]w/ \ourname} \\
      \midrule
      \textit{Text-only benchmarks $\uparrow$} & & & \\
      MMLU (5-shot)~
      {\tiny \color{gray} \citep{hendrycks2021measuring_mmlu}}
      & \textbf{66.38}      & 65.50               & \underline{66.33}   \\
      
      MMLU-Pro (5-shot)
      {\tiny \color{gray} ~\citep{NEURIPS2024_ad236ed_mmlu_pro}}
      & \underline{37.39}   & 37.38               & \textbf{37.68}      \\
      
      C-Eval (5-shot)
      {\tiny \color{gray} ~\citep{NEURIPS2023_c6ec1844_c_eval}}
      & \textbf{68.28}      & 65.82               & \underline{67.76}   \\
      
      TriviaQA (5-shot)
      {\tiny \color{gray} ~\citep{joshi-etal-2017-triviaqa}}
      & \textbf{62.57}      & 61.03               & \underline{61.99}   \\
      
      HellaSwag (0-shot)
      {\tiny \color{gray} ~\citep{zellers-etal-2019-hellaswag}}
      & \textbf{76.98}      & 76.35               & \underline{76.96}   \\
      
      PIQA (0-shot)
      {\tiny \color{gray} ~\citep{Bisk2019PIQARA}}
      & \textbf{80.79}      & 80.58               & \underline{80.63}   \\
      
      BBH (3-shot)
      {\tiny \color{gray} ~\citep{suzgun-etal-2023-challenging}}
      & \textbf{65.41}      & \underline{64.63}   & 64.10               \\
      
      DROP (F1) (1-shot)
      {\tiny \color{gray} ~\citep{dua-etal-2019-drop}}
      & 64.02               & \underline{65.85}   & \textbf{66.31}      \\
      
      RACE-High (5-shot)
      {\tiny \color{gray} ~\citep{lai-etal-2017-race_RACE}}
      & \textbf{49.83}      & 47.91               & \underline{49.26}   \\
      
      GSM8K (8-shot)
      {\tiny \color{gray} ~\citep{cobbe2021trainingverifierssolvemath_GSM8k}}
      & 70.05               & \textbf{71.42}      & \underline{70.89}   \\
      
      MATH (4-shot)
      {\tiny \color{gray} ~\citep{BENCHMARKS2021_be83ab3e_MATH}}
      & 38.34               & \underline{38.42}   & \textbf{40.38}      \\
      
      HumanEval (0-shot)
      {\tiny \color{gray} ~\citep{chen2021evaluatinglargelanguagemodels_HumanEval}}
      & \underline{42.07}   & \textbf{43.29}      & \textbf{43.29}      \\
      
      BigCodeBench (3-shot) \hspace{-1pt}%
      {\tiny \color{gray}\citep{ICLR2025_a6a90bcc_bigcodeBench}}
      & \underline{37.81}   & 37.72               & \textbf{37.98}      \\
      
      \textbf{Text-only Benchmarks Avg.}                           & \underline{58.46}   & 58.15               & \textbf{58.74}      \\
      \midrule
      
      \textit{Multimodal benchmarks $\uparrow$} & & & \\
      
      MMMU-Pro (4-shot)
      {\tiny \color{gray} ~\citep{yue-etal-2025-mmmu-pro}}
      & 28.18               & \textbf{29.51}      & \underline{28.61}   \\
      
      MMStar (4-shot)
      {\tiny \color{gray} ~\citep{NEURIPS2024_2f8ee6a3_MMStar}}
      & \textbf{47.41}      & 43.23               & \underline{46.26}   \\
      
      CVBench (4-shot)
      {\tiny \color{gray} ~\citep{NEURIPS2024_9ee3a664_CVBench}}
      & 58.00               & \underline{58.34}   & \textbf{61.26}      \\
      
      RealWorldQA (4-shot)
      {\tiny \color{gray} ~\citep{realworldqa}}
      & 55.29               & \underline{57.91}   & \textbf{58.43}      \\
      
      AI2D (4-shot)
      {\tiny \color{gray} ~\citep{AI2D}}
      & \underline{69.98}   & 69.79               & \textbf{70.24}      \\
      
      MathVista (4-shot)
      {\tiny \color{gray} ~\citep{ICLR2024_663bce02_mathvista}}
      & \textbf{46.80}      & \underline{46.20}   & 46.10               \\
      
      DocVQA (4-shot)
      {\tiny \color{gray} ~\citep{Mathew_2021_WACV_DocVQA}}
      & 89.79               & \textbf{91.38}      & \underline{90.84}   \\
      
      ChartQA (4-shot)
      {\tiny \color{gray} ~\citep{masry-etal-2022-chartqa}}
      & \underline{75.36}   & 74.12               & \textbf{75.52}      \\
      \textbf{MM Benchmarks Avg.}                                  & \underline{58.85}   & 58.81               & \textbf{59.66}      \\
      \midrule
      
      \textbf{Overall Benchmarks Avg.} $\uparrow$
      & \underline{58.61}   & 58.40               & \textbf{59.09}      \\
      Pile{\tiny \color{gray} ~\citep{gao2020pile800gbdatasetdiverse_Pile}} 
      Val. loss $\downarrow$                
      & \textbf{1.9073}     & 1.9216              & \underline{1.9178}  \\
      \bottomrule
    \end{tabularx}
    \endgroup
  \end{minipage}
\end{figure}

\begin{table}[!t]
  \centering
  \caption{MoE-94B \textbf{zero-shot} scores after SFT (mean $\pm$ SD over
    three SFT seeds per checkpoint). IFEval uses prompt-level accuracy. The best mean is \textbf{bold} and the second best is \underline{underlined}.}
  \label{tab:94b-sft}
  \begingroup
  \fontsize{9}{10}\selectfont
  \definecolor{sftReferenceGray}{HTML}{EFEFEF}
  \definecolor{sftBaselineBlue}{HTML}{EAF5FB}
  \definecolor{sftCorrectionBlue}{HTML}{D4EAF7}
  \setlength{\tabcolsep}{2.5pt}
  \renewcommand{\arraystretch}{1.08}
  \newcommand{\sftscore}[2]{$#1\,{\scriptstyle\pm\,#2}$}
  \begin{tabularx}{\linewidth}{
    @{}Xl
    >{\columncolor{sftReferenceGray}\centering\arraybackslash}p{.147\linewidth}
    >{\columncolor{sftBaselineBlue}\centering\arraybackslash}p{.147\linewidth}
    >{\columncolor{sftCorrectionBlue}\centering\arraybackslash}p{.212\linewidth}c@{}
  }
    \toprule
    SFT dataset & Metric $\uparrow$ & \textbf{W8A8} & \textbf{W4A4}
      & \textbf{W4A4} {\fontsize{8}{9.5}\selectfont w/ \ourname} & {\fontsize{8}{9.5}\selectfont Gain over W4A4 (pp)}\\
    \midrule
    UltraChat-200k & IFEval strict
      & \sftscore{\underline{32.47}}{1.19} & \sftscore{31.73}{0.59}
      & \sftscore{\mathbf{34.87}}{1.19} & $+3.14$\\
    & IFEval loose
      & \sftscore{\underline{35.24}}{1.23} & \sftscore{34.69}{0.21}
      & \sftscore{\mathbf{37.34}}{1.44} & $+2.65$\\
    \midrule
    MetaMathQA & GSM8K
      & \sftscore{\mathbf{70.41}}{0.19} & \sftscore{65.93}{0.53}
      & \sftscore{\underline{68.71}}{1.13} & $+2.78$\\
    & MATH-500
      & \sftscore{\mathbf{26.27}}{1.14} & \sftscore{23.00}{1.22}
      & \sftscore{\underline{25.40}}{1.74} & $+2.40$\\
    \bottomrule
  \end{tabularx}
  \endgroup
\end{table}

%% file: sections/05-experiment.tex
\section{Experiments and Analysis}
\label{sec:experiments}

\subsection{Experimental Setup}
\label{sec:subsection-exp-setup}

\begin{figure}[t]
  \centering
  \input{figures/tex/forward_controls}
\end{figure}

\paragraph{Models and training.}
Our main experiments cover two pre-norm MoE architecture families, including text-only and multimodal training. 
For diagnostics, we train MoE-3B, adapted from DeepSeek-V4~\citep{deepseekai2026deepseekv4highlyefficientmilliontoken}, on 39.3B tokens. 
For scaling experiments, we train 
10B, 21B, and 46B text-only MoEs on 60B, 126B, and 277B tokens,
respectively, and a 94B multimodal MoE on 566B tokens; 
these models downscale 
{DeepSeek-V4.1-Flash}~\citep{deepseekai2026deepseekv41flashpushinglimitskv} while omitting Engram~\citep{cheng2026conditionalmemoryscalablelookup_engram}.
Details are provided in App.~\ref{app:training-config}. 

\paragraph{Quantization setup.}
Unless otherwise specified, we quantize the routed-expert linear projections with MXFP4 W4A4 in \textit{all} MoE layers throughout training.
We set W4A16 as the weight-only reference for MoE-3B and W4A8/W8A8 as larger-scale baselines.
Other components remain at higher precision. Backward computation uses BF16 for MoE-3B and MXFP8 for larger models. 

\subsection{From-Scratch W4A4 Quantization-Aware Training at Scale}
\label{sec:subsection-exp-scaling}

Fig.~\ref{fig:cross-scale-train-loss} presents the W4A4 training-loss gap relative to W8A8 for the 10B--46B text-only and the 94B multimodal models.
The MoE-21B trajectories in Fig.~\ref{fig:internal-benchmark-pair} show that \ourname 
\textit{corrects} the biased activation-magnitude and Pre-FFN Norm weight trajectories relative to conventional W4A4 training, which adopts standard matrix-wise STE for activation quantization.

\paragraph{Base-model evaluation.}
Tab.~\ref{tab:94b-public-benchmarks} reports MoE-94B results on
13 text and 8 multimodal benchmarks covering language, reasoning,
coding, and multimodal understanding.
Across the 21 benchmarks, \ourname improves the average score over standard W4A4 by 0.69 percentage points (pp), more than twice the paired-bootstrap standard error. \ourname also lowers validation loss on all 22 Pile subsets (App.~\ref{app:benchmark-se}).

\paragraph{Supervised fine-tuning.}
Base-model benchmark rankings can sometimes differ from validation-loss rankings (Tab.~\ref{tab:94b-public-benchmarks}).
Following \citet{zhang2026trainbeforetest}, we evaluate
the same MoE-94B checkpoints after supervised fine-tuning (SFT).
We fine-tune on
{UltraChat-200k}~\citep{ding2023enhancing}
for one epoch and on
{MetaMathQA}~\citep{yu2024metamath}
for three epochs, retaining each checkpoint's pretraining precision and TetraBack setting. We evaluate on IFEval~\citep{zhou2023instructionfollowingevaluationlargelanguage}, GSM8K~\citep{cobbe2021trainingverifierssolvemath_GSM8k}, and MATH-500~\citep{BENCHMARKS2021_be83ab3e_MATH} in a zero-shot setting.
\ourname improves all four zero-shot scores by 2.40--3.14 pp
over standard W4A4 (Tab.~\ref{tab:94b-sft}).

\subsection{Ablation: Separating Backward Bias from Forward Quantization Error}
Can reducing forward quantization error in W4A4 also prevent the abnormal growth of activation and Norm magnitudes? 
We compare \ourname{} with three baselines that change the forward activation precision using the
same 3B MXFP4 W4A4 training setup:
\begin{itemize}[leftmargin=1.5em,itemsep=0pt,topsep=1pt,parsep=0pt,partopsep=0pt]
    \item \textbf{OutControl}: retaining selected $10\%$ outlier channels of activation in BF16~\citep{tetrajetv2};
    \item \textbf{HCP (activation-only)}: adding an MXFP4 activation-residual
    patch on selected $10\%$ hot channels for GEMM error compensation~\citep{dissectingoutliers};
    \item \begin{samepage}
    \textbf{Last-2-layer A8}: using MXFP8 for routed-expert FFN activations in the last $16.7\%$ of layers, inspired by~\citet{agrusa2026what}.\par
    \end{samepage}
\end{itemize}

As shown in Fig.~\ref{fig:ablation-forward-controls},
{forward-error compensation} can \textit{recover part of} the W4A4 loss gap to the BF16 baseline on MoE-3B, 
but \textbf{does not fully correct} the abnormal Pre-FFN Norm and activation-magnitude dynamics.
In contrast, \textbf{\ourname} directly corrects the optimization drift \emph{without modifying the forward}.
This suggests that forward compensation addresses only part of the W4A4 problem; the backward optimization bias remains and should be corrected separately.

\begin{figure}[t]
  \centering
  \input{figures/tex/linear_position_ablation}
\end{figure}

\subsection{Generalization and Practicality}
\label{sec:subsection_nvfp4_generalize_prac}
\paragraph{NVFP4 training.} We find this optimization bias also exists in NVFP4~\citep{nvfp4format} training, so we extend \ourname to NVFP4 quantization with a similar gradient correction. 
As shown in App.~\ref{app:nvfp4},
\ourname improves training and corrects the optimization drift.

\paragraph{Additional architectures and attention projection quantization.}
We further conduct experiments on Llama~3.2~\citep{meta2024llama32}, Qwen3 MoE~\citep{yang2025qwen3technicalreport}, and OLMo2~\citep{olmo20252olmo2furious} and observe \emph{the same optimization drift} under standard W4A4 training when FFNs are quantized.
\ourname effectively suppresses this drift of W4A4 training and recovers $31.2$--$60.0\%$
of the evaluation loss gap to W4A16.
On MoE-3B, when we also quantize the attention projections,
the drift extends to the Pre-Attention Norm weights.
\ourname curbs this drift and recovers $34.3\%$ of the Pile
validation loss gap to W4A16 (App.~\ref{app:additional-architectures}).

\paragraph{Implementation.}
Practically, \ourname modifies only the backward computation, leaving the forward path unchanged
and adding no inference-time overhead. During training, the group-wise correction can be fused into
existing activation-quantization and SwiGLU backward kernels following the computation of input
gradients. 
We provide pseudocode for an MXFP4 linear layer in
App.~\ref{app:tetraback-pseudocode}.

%% file: figures/tex/forward_controls.tex
\includegraphics[width=\linewidth]{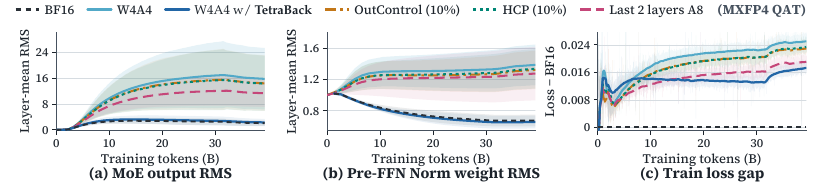}
\caption{Forward-precision baselines in MoE-3B MXFP4 W4A4 training. MoE output RMS (a) and Pre-FFN Norm weight RMS (b) remain elevated.}
\label{fig:ablation-forward-controls}

%% file: figures/tex/linear_position_ablation.tex
\includegraphics[width=\linewidth]{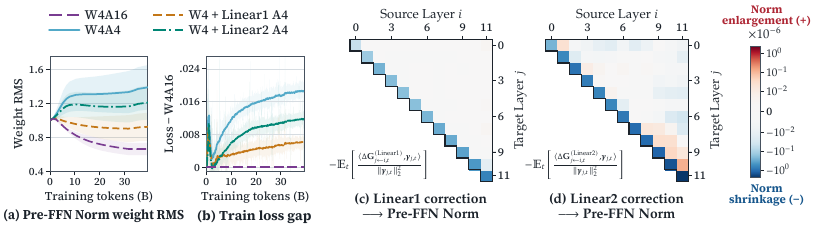}
\caption{Tracing the Pre-FFN Norm drift and the correction effect on W4A4 training of MoE-3B.
\textbf{(a,b)} Either \texttt{Linear1} or \texttt{Linear2} activation quantization increases Pre-FFN Norm weight RMS and train loss w/o \ourname.
\textbf{(c,d)} We enable the gradient correction at one Linear input for one layer $i$ at a time, and trace its \textit{backpropagated effect} to the upstream Norm layers $j\le i$ by Eq.~\eqref{eq:norm-correction-radial}. 
}
\label{fig:linear-ablation-influence}

%% file: sections/06-analysis.tex
\subsection{How Does the Gradient Correction Term Affect Upstream Norms?}
\label{sec:analysis-gradient-propagation}

In this subsection, we analyze how the gradient correction of the FFN activation quantizer changes the optimization of preceding Norms.
We first isolate activation quantization at the two FFN linears.
We find that quantizing either \texttt{Linear1} or \texttt{Linear2} alone raises the
Pre-FFN Norm scale and increases the training-loss gap without \ourname correction, with a
substantially stronger effect from \texttt{Linear2}
(Fig.~\ref{fig:linear-ablation-influence}(a,b)).
This shows that activation quantization at both FFN projections
contributes to the optimization drift identified in
Sec.~\ref{sec:sec_background_and_problem}.

We then ask how the added correction term $\Delta \Gv_{\Xv_i}$ in layer $i$ affects the upstream Norms at layer $j~(j\leq i)$.
Recall that \ourname restores 
the scale-dependent term obtained by
decomposing the input Jacobian
$\partial \widehat{\Xv}_g/\partial \Xv_g$.
For each microscaling group $g$, the omitted contribution to
$X_{g,l}$ is
\begin{equation*}
\Delta G_{g,l}
=
\left[
\sum_{r=0}^{31}
\frac{\partial \Lc}{\partial \widehat X_{g,r}}
\frac{\partial \widehat X_{g,r}}{\partial S_g}
\right]
\frac{\partial S_g}{\partial M_g}
\frac{\partial M_g}{\partial X_{g,l}},
\qquad l\in\{0,\ldots,31\}.
\end{equation*}
For either \texttt{Linear1} or \texttt{Linear2} in source layer $i$,
denote its quantizer input by $\Xv_i$ and the corresponding \ourname
correction by $\Delta\Gv_{\Xv_i}$. Its component corresponding to $X_{g,l}$ is $\Delta G_{g,l}$.
We backpropagate only this additional gradient through the original
network to each upstream Pre-FFN Norm weight
$\boldsymbol{\gamma}_j$, $j\le i$:
\[
\Delta \mathbf G_{j\leftarrow i}
=
\left(
\frac{
\partial\,\operatorname{vec}(\mathbf X_i)
}{
\partial\,\boldsymbol{\gamma}_j^{\top}
}
\right)^{\!\top}
\operatorname{vec}(\Delta \mathbf G_{\mathbf X_i}).
\]
We measure its effect on the Norm scale by
\begin{equation}
H_{j\leftarrow i}
=
-\mathbb{E}_t
\left[
\frac{
\left\langle
\Delta\mathbf G_{j\leftarrow i,t},
\boldsymbol{\gamma}_{j,t}
\right\rangle
}{
\|\boldsymbol{\gamma}_{j,t}\|_2^2
}
\right].
\label{eq:norm-correction-radial}
\end{equation}
Thus, $H_{j\leftarrow i}<0$ corresponds to a correction that tends to \textit{shrink} the 
Norm weight scale under gradient descent, while $H_{j\leftarrow i}>0$ tends to \textit{enlarge} it. 
The value $|H_{j\leftarrow i}|$ indicates the strength of such effects. The metric is averaged over steps $t$ across a window ($t=2 \text k\sim2.5\text k$ steps in Fig.~\ref{fig:linear-ablation-influence}).

Fig.~\ref{fig:linear-ablation-influence}(c,d) shows that the correction effect is strongly concentrated on the \emph{same-layer} Norm ($j=i$) and is predominantly a shrinking effect, especially
for \texttt{Linear2}. 
This matches the stronger drift induced by
\texttt{Linear2} in Fig.~\ref{fig:linear-ablation-influence}(a,b), and 
\textbf{directly explains why correction can curb the abnormal growth of Pre-FFN Norms under W4A4}. 
Equivalently, omitting this correction induces an enlarging bias on the same-layer Pre-FFN Norm weight. 
More analysis on the effect of \ourname 
is in App.~\ref{sec:app_sec_more_analysis_effect_TetraBack}.

%% file: sections/related-work.tex
\section{Related Work}
\label{sec:related_work}

\paragraph{Post-training quantization.}
Post-training quantization (PTQ) quantizes pretrained models for efficient inference.
For large language models (LLMs), SmoothQuant~\citep{smoothquant}
addresses activation outliers by shifting quantization difficulty to weights.
Subsequent methods introduce fixed rotations in QuaRot~\citep{quarot},
learned rotations in SpinQuant~\citep{spinquant}, and more general
affine transformations in FlatQuant~\citep{flatquant}. 
These approaches avoid end-to-end retraining but can incur substantial
accuracy degradation at low bit widths.
Other work improves model robustness to subsequent 4-bit PTQ by suppressing activation outliers during pre-training~\citep{park-etal-2025-outlier}.

\vspace{-8pt}
\paragraph{Low-bit representations and scaling.}
Recent work also revisits the representations and scaling rules of Microscaling~\citep{microscaling2023}:
any4~\citep{pmlr-v267-elhoushi25a_any4} learns arbitrary 4-bit codebooks, Four Over Six~\citep{fouroversix} adaptively modifies NVFP4 block scaling, and \citet{zhao2026rethinkingshrinkagebiasllm} advocate uniform 4-bit
representations to mitigate E2M1 shrinkage bias. 
These methods modify the quantizer, whereas our work keeps
the quantizer unchanged and corrects an overlooked backward bias from the omitted shared-scale gradient path.

\vspace{-8pt}
\paragraph{Four-bit training.}
Four-bit training incorporates four-bit quantization into model optimization for efficient inference or training, targeting weights, backward operands, and activations.

\textit{Weight quantization} reduces storage and arithmetic costs but can cause optimization challenges.
To address master-weight oscillations between adjacent quantization levels,
\citet{overcomeosci} use dampening and iterative weight freezing, while TetraJet-v2~\citep{tetrajetv2} periodically resets oscillating master weights to quantization bin centers.
Separately, CAGE~\citep{cage} adds curvature-aware corrections to the weight STE, while earlier EWGS~\citep{9578025_EWGSq} uses error-aware
 gradient scaling by Hessian estimates.
The optimization issue studied in this work arises from microscaled \textit{activation} quantization rather than weight quantization.

\textit{Backward quantization} accelerates training by reducing the precision
of operands used in gradient computation.
\citet{mxfp4training} combine stochastic rounding with
random Hadamard transforms for unbiased gradient estimation; NVIDIA's NVFP4 recipe~\citep{nvfp4training}
similarly transforms GEMM operands to mitigate outliers.
TetraJet~\citep{tetrajet} first introduced forward-aligned double MXFP4 quantization for unbiased estimation of the corresponding STE gradients, which TetraJet-v2~\citep{tetrajetv2} extends to NVFP4.
Quartet II~\citep{quartetii} further reduces backward quantization variance while preserving unbiasedness.
Our work examines an activation-quantization-induced optimization bias that persists even with BF16 backward computation.

\vspace{-10pt}
\paragraph{Activation quantization and optimization.}
Prior work on training with four-bit activations largely focuses on
handling outliers and evolving activation distributions.
\citet{wangfp4} combine outlier clamping with compensation
to reduce activation quantization error.
Metis~\citep{metis} partitions anisotropic spectra into narrower
sub-distributions for separate quantization, preserving spectral structure.
TetraJet-v2~\citep{tetrajetv2} retains selected activation channels in higher precision, while \citet{dissectingoutliers}
trace the emergence of persistent hot channels and compensate
for their quantization residuals.
These approaches primarily improve representational accuracy.
FoG~\citep{NEURIPS2025_51ffd066} studies training instability and loss
divergence from outlier amplification in FP8 training, distinct
from our \textit{stable yet persistently biased} W4A4 training trajectory.
Our work corrects an optimization bias in microscaled W4A4 QAT
that drives harmful growth in Pre-FFN Norm weights and
activation magnitudes, without adding inference computation.

%% file: sections/appendix_main.tex
\input{sections/appendix/training_config}
\input{sections/appendix/mxfp4_details}
\input{sections/appendix/tetraback_derivation}
\input{sections/appendix/mxfp4_ste_comparison}
\input{sections/appendix/analysis_activation_only}
\input{sections/appendix/experiments_more}

\input{sections/appendix/analysis_correction_on_norm}
\input{sections/appendix/tetraback_pseudocode}

%% file: sections/appendix/training_config.tex
\section{Model Details and Training Configurations}
\label{app:training-config}

\paragraph{MoE-3B: adapted from DeepSeek-V4.}
MoE-3B is adapted from the DeepSeek-V4 MoE\newline
\citep{deepseekai2026deepseekv4highlyefficientmilliontoken} including four-stream
$m$HC~\citep{xie2026mhc}, first-layer hash routing, and square-root softplus routing scores.
We instead use a modified Attention design for MoE-3B without sparse attention: we adopt GQA~\citep{ainslie-etal-2023-gqa} with 8 KV heads with learned per-head softmax-denominator biases \citep{gptoss}.
We use a SwiGLU clamp
threshold of $10$.

\vspace{-10pt}
\paragraph{Scaling models: adapted from DeepSeek-V4.1-Flash.}
Our $10$B--$94$B models adapt downscaled DeepSeek-V4.1-Flash
\citep{deepseekai2026deepseekv41flashpushinglimitskv},
retaining CSA$2$ and four-stream $m$HC \citep{xie2026mhc} but omitting Engram \citep{cheng2026conditionalmemoryscalablelookup_engram}.
We train the $10$B--$46$B models on text only. The $94$B model additionally uses a vision encoder and projector,
with the encoder frozen throughout training; the MoE-94B training mixture assigns a weight of $1/8$ to multimodal data and $7/8$ to text-only data.

\vspace{-10pt}
\paragraph{Optimizer details.}
AdamW~\citep{loshchilov2018decoupled_adamW} uses $(\beta_1,\beta_2)=(0.9,0.95)$ and
$\epsilon=10^{-20}$.
Muon~\citep{jordan2024muon} uses Nesterov momentum $0.95$, $10$ Newton--Schulz
iterations, and a learning-rate multiplier of $0.18$.
RMSNorms, token embeddings, and the LM head are optimized with AdamW.

\vspace{-5pt}
\begin{table}[H]
  \centering
  \caption{Model architectures and training configurations.}
  \label{tab:model-training-setup}
  \begingroup
  \footnotesize
  \setlength{\tabcolsep}{3pt}
  \renewcommand{\arraystretch}{1.07}
  \setlength{\aboverulesep}{0pt}
  \setlength{\belowrulesep}{0pt}
  \setlength{\extrarowheight}{.05pt}
  \newcommand{\familydivider}{%
    \hspace{3pt}{\color{black!45}\vrule width .6pt}\hspace{3pt}%
  }
  \newcommand{\modelgroup}[1]{%
    \multicolumn{2}{@{}l@{\familydivider}}{%
      \rule{0pt}{10pt}\color{black!70}\bfseries\itshape #1%
    } & \multicolumn{4}{c}{}\\[1pt]
  }
  \newcommand{\modeldash}{\textemdash}
  \newcommand{\modelname}[1]{%
    {\textbf{MoE\text{-}$\mathbf{#1}$B}}%
  }
  \begin{tabularx}{\linewidth}{
    @{}>{\raggedright\arraybackslash}X
    >{\centering\arraybackslash}p{.115\linewidth}
    @{\familydivider}
    *{4}{>{\centering\arraybackslash}p{.115\linewidth}}@{}
  }
    \toprule
    \rule{0pt}{10pt}
      & \modelname{3} & \modelname{10}
      & \modelname{21} & \modelname{46}
      & \modelname{94}\\
      & \textit{Ablations}
      & \multicolumn{4}{c}{\textit{Scaling experiments}}\\
    \midrule
    \modelgroup{Architecture}
    Transformer layers & $12$ & $16$ & $22$ & $22$ & $34$\\
    Hidden dimension
      & $1{,}280$ & $1{,}024$ & $1{,}536$ & $2{,}304$ & $2{,}304$\\
    Attention$^{a}$
      & GQA & \multicolumn{4}{c}{CSA$2$ (with SWA)}\\
    Query heads & $16$ & $8$ & $16$ & $16$ & $24$\\
    QK dims. (non-RoPE / RoPE)
      & $128/64$ & \multicolumn{4}{c}{$448/64$}\\
    Sequence length & $4{,}096$ & \multicolumn{4}{c}{$65{,}536$}\\
    FFN activation
      & SwiGLU & \multicolumn{4}{c}{SwiGLU}\\
    Per-expert FFN dimension
      & $896$ & $512$ & $512$ & $768$ & $1{,}024$\\
    Experts (shared / routed / top-$k$)
      & $2/64/6$ & \multicolumn{4}{c}{$1/384/6$}\\
    \midrule
    \modelgroup{Parameter counts}
    Total parameters
      & $3.20\mathrm{B}$ & $10.05\mathrm{B}$ & $20.70\mathrm{B}$
      & $46.00\mathrm{B}$ & $94.62\mathrm{B}$\\
    Activated parameters
      & $0.80\mathrm{B}$ & $0.41\mathrm{B}$ & $0.88\mathrm{B}$
      & $1.56\mathrm{B}$ & $3.36\mathrm{B}$\\
    Vision encoder (frozen)
      & \modeldash & \modeldash & \modeldash & \modeldash
      & $0.41\mathrm{B}$\\
    Visual projector
      & \modeldash & \modeldash & \modeldash & \modeldash
      & $0.027\mathrm{B}$\\
    \midrule
    \modelgroup{Optimization and scheduler}
    Peak learning rate
      & $8.6\times10^{-4}$ & $5.7\times10^{-4}$
      & $5.2\times10^{-4}$ & $4.7\times10^{-4}$
      & $3.7\times10^{-4}$\\
    Tokens per optimizer step
      & $1.31\mathrm{M}$ & $1.57\mathrm{M}$ & $2.62\mathrm{M}$
      & $4.19\mathrm{M}$ & $6.29\mathrm{M}$\\
    Total optimizer steps
      & $30{,}000$ & $38{,}000$ & $48{,}000$
      & $66{,}000$ & $90{,}000$\\
    Nominal training tokens
      & $39.3\mathrm{B}$ & $59.8\mathrm{B}$ & $125.8\mathrm{B}$
      & $276.8\mathrm{B}$ & $566.2\mathrm{B}$\\
    Warm-up steps
      & $2{,}000$ & \multicolumn{4}{c}{$2{,}000$}\\
    Decay schedule$^{b}$ & $2$-stage
      & \multicolumn{4}{c}{Cosine decay (final $30\%$)}\\
    Final / peak learning rate & $0.1$ & \multicolumn{4}{c}{$0.1$}\\
    Weight decay / grad. clipping & $0.1$ / none
      & \multicolumn{4}{c}{$0.1$ / none}\\
    Reference precision & BF$16$
      & \multicolumn{4}{c}{MXFP$8$}\\
    \bottomrule
  \end{tabularx}
  \par\vspace{3pt}
  \begin{minipage}{\linewidth}
    \scriptsize\raggedright
    $^{a}$ GQA: grouped-query attention
    \citep{ainslie-etal-2023-gqa}; SWA: sliding-window attention~\citep{beltagy2020longformerlongdocumenttransformer_SWA}.
    MoE-$3$B uses $8$ KV heads and learned softmax-denominator
    biases \citep{gptoss}.
    CSA$2$ uses layer-local SWA and depth-adapted KV/index sharing.
    \par
    $^{b}$ MoE-3B follows the two-stage multi-step learning-rate schedule of DeepSeek LLM~\citep{deepseekai2024deepseekllmscalingopensource}.
    \par
    $^{*}$ Other References: RoPE \citep{su2023roformerenhancedtransformerrotary};
    SwiGLU \citep{shazeer2020gluvariantsimprovetransformer_swiglu};
    MoE \citep{shazeer2017_moe};
    MX formats \citep{microscaling2023}.
  \end{minipage}
  \endgroup
\end{table}

\paragraph{Quantization settings.}
We apply weight and activation quantization to the two
linear projections in routed experts, while keeping other components in higher precision.
This is consistent with the predominantly Pre-FFN Norm
scale growth observed in Sec.~\ref{sec:sec_background_and_problem}.

\paragraph{Loss reporting.} 
The loss of multimodal MoE-94B includes both text-only and multimodal sequences.
The recovery rates in Fig.~\ref{fig:intro-recovery}
are from the averaged final-$200$-step loss.
The plotted loss curves use moving averages over $200$ / $500$ steps. Faint lines show unsmoothed data.

%% file: sections/appendix/mxfp4_details.tex
\section{MXFP4 Quantization Details}
\label{app:mxfp4_details}

Throughout this work, we use the MXFP4 format of
\citet{microscaling2023} with the truncation-free scaling rule
of \citet{tetrajet}.

\paragraph{Microscaling format.}
For an input matrix $\Xv$, MXFP4 partitions elements along the reduction
dimension into groups of 32.
For each grouped input $
    \Xv_g
    =
    \{X_{g,i}\}_{i=0}^{31},
$ to be quantized, 
the quantized elements are represented in E2M1 and share a single
power-of-two scale $S_g$ represented in UE8M0.
Here, $\mathrm{E}x\mathrm{M}y$ denotes a floating-point format with one
sign bit, $x$ exponent bits, and $y$ mantissa bits, while
$\mathrm{UE}x\mathrm{M}y$ denotes its unsigned counterpart.

\paragraph{Group-wise scale computation.}
Let
\begin{equation*}
    M_g
    :=
    \max_{0\le i<32}
    |X_{g,i}|
    \label{eq:app_mxfp4_absmax}
\end{equation*}
denote the maximum absolute value of group $g$.
We adopt the truncation-free MXFP4 scaling rule
~\citep{tetrajet},
\begin{equation}
    S_g
    =
    2^{
        \left\lceil
        \log_2
        \frac{M_g}{6}
        \right\rceil
    },
    \label{eq:app_mxfp4_scale}
\end{equation}
where $6$ is the largest finite magnitude representable by E2M1.

For a fixed nonzero scale $S_g$,
Eq.~\eqref{eq:app_mxfp4_scale} implies
\begin{equation*}
    3S_g
    <
    M_g
    \leq
    6S_g.
    \label{eq:app_mxfp4_scale_interval}
\end{equation*}
Therefore, the group absolute maximum remains within the representable E2M1 range
after normalization by $S_g$.
The scale changes only when $M_g/6$ crosses the boundary between two
adjacent power-of-two intervals.

\paragraph{Quantization and dequantization.}
Given the shared scale $S_g$, each element is quantized as
\begin{equation}
    \bar X_{g,i}
    =
    \operatorname{Round}_{\mathrm{E2M1}}
    \left(
        \frac{X_{g,i}}{S_g}
    \right),
    \qquad
    i=0,\ldots,31.
    \nonumber
\end{equation}
The corresponding quantized-dequantized value is
\begin{equation}
    \widehat X_{g,i}
    :=
    Q(\Xv)_{g,i}
    =
    S_g \bar X_{g,i}.
    \label{eq:app_mxfp4_dequantize}
\end{equation}

A group is therefore represented by its 32 E2M1 values together
with a shared UE8M0 scale,
$
    \left(
        \{\bar X_{g,i}\}_{i=0}^{31},
        S_g
    \right)
$.
Throughout the paper, we use $\widehat{\Xv}=Q(\Xv)$ to denote the
quantized-dequantized tensor in
Eq.~\eqref{eq:app_mxfp4_dequantize}
for mathematical convenience.

For the NVFP4 format in the ablation study (Sec.~\ref{sec:subsection_nvfp4_generalize_prac}), we follow the details of~\citet{nvfp4format}: we use E4M3 per-group scale factors and a global FP32 scale. We apply the gradient correction to the group-level E4M3
scales, treating the global FP32 scale as constant in the backward pass. The NVFP4's corresponding gradient
correction results are in App.~\ref{app:nvfp4}.

%% file: sections/appendix/tetraback_derivation.tex
\section{Derivation of the \ourname Gradient}
\label{app:tetraback_derivation}

We provide the full derivation of the \ourname correction in
Eq.~\eqref{eq:tetraback_closed_form}.
We use the MXFP4 notation defined in
App.~\ref{app:mxfp4_details}.
For each group $\Xv_g=\{X_{g,i}\}_{i=0}^{31}$, let
$\widehat{\Xv}_g=Q(\Xv)_g$ denote its quantized-dequantized output,
$M_g$ denote its absolute maximum, and $S_g$ denote its shared scale.

\subsection{Gradient Decomposition}
\label{app:tetraback_decomposition}

Define the incoming gradient
\begin{equation}
    G_{g,i}
    :=
    \frac{\partial \Lc}{\partial \widehat X_{g,i}}.
    \label{eq:app_tetraback_incoming_gradient}
    \nonumber
\end{equation}
The total input gradient is
\begin{equation}
    \frac{\partial \Lc}{\partial X_{g,j}}
    =
    \sum_{i=0}^{31}
    G_{g,i}
    \frac{\partial \widehat X_{g,i}}
         {\partial X_{g,j}}.
    \label{eq:app_tetraback_total_gradient}
\end{equation}

As the shared scale depends on the group input,
$\widehat X_{g,i}$ depends on $X_{g,j}$ both directly and through
$S_g$:
\begin{align}
    \frac{\partial \widehat X_{g,i}}
         {\partial X_{g,j}}
    ={}&
    \left.
    \frac{\partial \widehat X_{g,i}}
         {\partial X_{g,j}}
    \right|_{S_g}
    +
    \frac{\partial \widehat X_{g,i}}{\partial S_g}
    \frac{\partial S_g}{\partial M_g}
    \frac{\partial M_g}{\partial X_{g,j}}.
    \label{eq:app_tetraback_path_decomposition}
\end{align}
Here the first term differentiates with respect to $X_{g,j}$ while treating $S_g$ as a constant. Since the MXFP4 adopts the truncation-free scaling~\citep{tetrajet}, applying the identity STE to the direct quantization path gives
\begin{equation}
    \left.
    \frac{\partial \widehat X_{g,i}}
         {\partial X_{g,j}}
    \right|_{S_g}
    \approx
    \mathbf{1}\{i=j\}.
    \label{eq:app_tetraback_direct_path}
    \nonumber
\end{equation}
Substituting this into
Eq.~\eqref{eq:app_tetraback_total_gradient} yields
\begin{align}
    \frac{\partial \Lc}{\partial X_{g,j}}
    \approx{}&
    G_{g,j}
    +
    \left[
        \sum_{i=0}^{31}
        G_{g,i}
        \frac{\partial \widehat X_{g,i}}{\partial S_g}
    \right]
    \frac{\partial S_g}{\partial M_g}
    \frac{\partial M_g}{\partial X_{g,j}}.
    \label{eq:app_tetraback_general}
\end{align}
The first term is the conventional matrix-wise STE, while the second term
is the scale-dependent path restored by \ourname.

\subsection{Derivatives Along the Scale Path}
\label{app:tetraback_scale_path}

\paragraph{Derivative of the quantized output with respect to the scale.}
From App.~\ref{app:mxfp4_details},
\begin{equation*}
    \widehat X_{g,i}
    =
    S_g
    \operatorname{Round}_{\mathrm{E2M1}}
    \left(
        \frac{X_{g,i}}{S_g}
    \right).
\end{equation*}
Applying an identity STE to E2M1 rounding while retaining the derivatives
of normalization and rescaling gives
\begin{align}
    \frac{\partial \widehat X_{g,i}}{\partial S_g}
    &\approx
    \bar X_{g,i}
    +
    S_g
    \left(
        -\frac{X_{g,i}}{S_g^2}
    \right)
    =
    \frac{\widehat X_{g,i}-X_{g,i}}{S_g}.
    \label{eq:app_tetraback_qdq_scale}
\end{align}
This has the same algebraic form as the step-size derivative in LSQ~\citep{Esser2020LEARNED} in the non-clipped regime (in MXFP4, we adopt the truncation-free scaling, so there is no clipping-mask in STE): the scale gradient is determined by the quantization residual. Here, however, $S_g$ is an input-dependent shared scale rather than a learnable quantization parameter, so this derivative should contribute to the upstream activation gradient through the scale path.

\paragraph{Surrogate derivative of the shared scale.}
The exact MXFP4 scale is a power-of-two staircase function of $M_g$ and
therefore has zero derivative almost everywhere.
We instead use a surrogate
$\widetilde S_g(M_g)$ only for the backward derivative:
\begin{equation}
    \frac{\partial S_g}{\partial M_g}
    \approx
    \widetilde S_g'(M_g).
    \label{eq:app_tetraback_scale_surrogate_general}
\end{equation}

App.~\ref{app:mxfp4_details} shows that a fixed forward scale $S_g$
corresponds to
\begin{equation}
    3S_g < M_g \leq 6S_g.
    \nonumber
\end{equation}
Our default surrogate passes linearly through the midpoint
$(4.5S_g,S_g)$ of each interval:
\begin{equation}
    \widetilde S_g(M_g)
    =
    \frac{M_g}{4.5},
    \qquad
    \widetilde S_g'(M_g)
    =
    \frac{1}{4.5}.
    \label{eq:app_tetraback_default_surrogate}
\end{equation}
Only the derivative in
Eq.~\eqref{eq:app_tetraback_default_surrogate} is used during backward;
the forward pass always uses the exact MXFP4 scale.
Alternative surrogate choices are studied in
App.~\ref{sec:app_analysis-surrogate}.

\paragraph{Derivative of the group absmax.}
Let
\begin{equation}
    j_g^*
    :=
    \operatorname*{arg\,max}_{i}
    |X_{g,i}|.
    \nonumber
\end{equation}
For a unique maximum,
\begin{equation}
    \frac{\partial M_g}{\partial X_{g,j}}
    =
    \operatorname{sign}(X_{g,j})
    \mathbf{1}\{j=j_g^*\}.
    \label{eq:app_tetraback_absmax}
\end{equation}
At a nonzero tie, we select the first maximizing element, corresponding
to one valid subgradient of the absmax operation.

\subsection{Combined Input Gradient}
\label{app:tetraback_combined}

Substituting
Eqs.~\eqref{eq:app_tetraback_qdq_scale},
\eqref{eq:app_tetraback_scale_surrogate_general}, and
\eqref{eq:app_tetraback_absmax}
into Eq.~\eqref{eq:app_tetraback_general} gives
\begin{align}
    \frac{\partial \Lc}{\partial X_{g,j}}
    \approx{}&
    \frac{\partial \Lc}{\partial\widehat X_{g,j}}
    +
    \mathbf{1}\{j=j_g^*\}
    \frac{
        \operatorname{sign}(X_{g,j})
        \widetilde S_g'(M_g)
    }{S_g}
    \sum_{i=0}^{31}
    \frac{\partial\Lc}{\partial\widehat X_{g,i}}
    \bigl(
        \widehat X_{g,i}-X_{g,i}
    \bigr),
    \label{eq:app_tetraback_combined_gradient}
\end{align}
which is Eq.~\eqref{eq:tetraback_closed_form} in the main text.

\paragraph{Group-wise form.}
The scalar correction to the input gradient at $X_{g,j}$ can be written as
\begin{equation}
    \Delta G_{g,j}
    =
    \mathbf{1}\{j=j_g^*\}
    \frac{
        \operatorname{sign}(X_{g,j})
        \widetilde S_g'(M_g)
    }{S_g}
    \left\langle
        \frac{\partial \Lc}
             {\partial \widehat{\Xv}_g},
        \widehat{\Xv}_g-\Xv_g
    \right\rangle.
    \label{eq:app_tetraback_sparse_form}
\end{equation}
This expression shows that the correction requires only one length-$32$ inner product per group.

%% file: sections/appendix/mxfp4_ste_comparison.tex
\section{Differentiable Surrogates for the Scale Factor in MXFP4}
\label{sec:app_analysis-surrogate}

For a nonzero group $\Xv_g=\{X_{g,i}\}_{i=0}^{31}$, let
$\widehat{\Xv}_g=Q(\Xv)_g$ denote its quantized-dequantized output, $M_g$ denote its absolute maximum, and $S_g$ denote its shared scale.
Recall that
\begin{equation*}
    S_g
    =
    2^{
        \left\lceil
        \log_2(M_g/6)
        \right\rceil
    }=:\operatorname{Pow2Ceil}(M_g/6).
\end{equation*}
We propose three different backward surrogates for
$\partial S_g/\partial M_g$:
\begin{itemize}[leftmargin=1.5em, topsep=0pt, itemsep=4pt]

\item \textbf{FullSTE.}
Treat the entire power-of-two scale selection as an identity STE applied to
$M_g/6$:
\begin{equation*}
    S_g
    =
    \operatorname{Pow2Ceil}(M_g/6)
    \quad\Longrightarrow\quad
    \frac{\partial S_g}{\partial M_g}
    \approx
    \frac{1}{6}.
\end{equation*}
\item \textbf{ExpSTE.}
Apply the identity STE only to the \textit{ceiling} operation, while retaining the derivatives of the logarithm and exponential:
\begin{align*}
    \frac{\partial S_g}{\partial M_g}
    \approx
    S_g \ln 2
    \cdot
    \frac{\partial}{\partial M_g}
    \log_2(M_g/6) =
    \frac{S_g}{M_g}.
\end{align*}

\item \textbf{MidSTE (\ourname).}
For a fixed forward scale $S_g$, we have $3S_g<M_g\leq6S_g$.
We approximate the ExpSTE derivative $S_g/M_g$ by its value at the
midpoint of this interval, $M_g=4.5S_g$:
\begin{equation*}
    \frac{\partial S_g}{\partial M_g}
    \approx
    \left.\frac{S_g}{M_g}\right|_{M_g=4.5S_g}
    =
    \frac{1}{4.5}.
\end{equation*}
Equivalently, this corresponds to the local linear surrogate
$\widetilde S_g(M_g)=M_g/4.5$ passing through the midpoint of each scale interval.
\end{itemize}

Here, the corresponding $\widetilde S_g(M_g)$ functions are shown in Fig.~\ref{fig:scale-ste-absmax-3b}.

\input{figures/tex/mxfp4_scale_surrogate_analysis}

All three scale-gradient surrogates improve over standard W4A4 training (Fig.~\ref{fig:scale-ste-absmax-3b}), showing that the benefit is 
\textit{not specific to the particular surrogate} used by \ourname, 
but primarily comes from restoring the missing scale-dependent gradient path.

The choice of surrogate nevertheless affects the correction \textit{strength}.
FullSTE uses the constant derivative $1/6$, which is no larger than the
ExpSTE derivative $S_g/M_g\in[1/6,1/3)$ within each scale interval, and
accordingly only partially restores the shifted $M_g$ distributions in
Fig.~\ref{fig:scale-ste-absmax-3b}(b,c).
In contrast, ExpSTE and MidSTE bring the distributions substantially closer to
W4A16 and achieve nearly identical training losses, with MidSTE providing a closer match to the W4A16 $M_g$ distributions.
We therefore use MidSTE as the default for its simple constant derivative.
The comparable behavior of ExpSTE further suggests that the effectiveness of
\ourname does not rely on the exact choice of the MidSTE derivative.

%% file: figures/tex/mxfp4_scale_surrogate_analysis.tex
\begin{figure}[t]
  \centering
  \includegraphics[width=\linewidth]{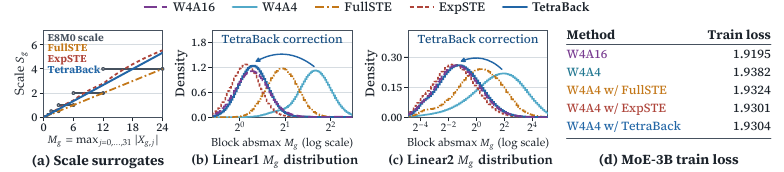}
  \caption{Scale-gradient estimators in MoE-3B training.
     \textbf{(a)} FullSTE, ExpSTE, and MidSTE (\textbf{\ourname}) use backward surrogate derivatives $1/6$, $S_g/M_g$, and $1/4.5$, respectively. The curves show the corresponding surrogate functions.
     \textbf{(b,c)} Group-absolute-maximum distributions at the final checkpoints. Histograms use $\log_2 M_g$ bins.
     \textbf{(d)} Mean train loss over the final 200 steps.}
  \label{fig:scale-ste-absmax-3b}
\end{figure}

%% file: sections/appendix/analysis_activation_only.tex
\section{Why Apply \ourname Only to Activation Quantization?}
\label{app:activation-vs-weight-correction}

\noindent
\begin{minipage}[t]{0.491\linewidth}
  \paragraph{Activation-side versus weight-side correction.}
  Although the missing scale-dependent gradient exists for both activation
  and weight microscaling, we apply \ourname \textit{only to activation quantization}.
  Empirically, 
  the weight-side
  correction has little effect under W4A16 and does not improve training for W4A4
  (Tab.~\ref{tab:activation-weight-correction}).
  This is also consistent with the observation in Sec.~\ref{sec:sec_background_and_problem}
  that weight-only quantization \textit{does not} induce the abnormal Norm and activation trajectories: W4A16 remains close to the unquantized-activation baseline,
  whereas the drift emerges only after activation quantization is introduced.
\end{minipage}\hfill%
\begin{minipage}[t]{0.48\linewidth}
  \vspace{0pt}
  \captionsetup{type=table}
  \centering
  \caption{Activation- and weight-side gradient corrections in MoE-3B  training.
  Training loss is averaged over the final 200 steps.}
  \label{tab:activation-weight-correction}
  \footnotesize
  \setlength{\tabcolsep}{3pt}
  \renewcommand{\arraystretch}{1.38}
  \setlength{\heavyrulewidth}{0.9pt}
  \begin{tabular}{cccc}
    \toprule
    \textbf{Precision} & \textbf{Act.\ corr.} & \textbf{Weight corr.} & \textbf{Train loss} $\downarrow$\\
    \midrule
    W4A16 & $\times$ & $\times$ &        1.9195\\
    W4A16 & $\times$ & $\checkmark$ &    1.9186\\
    \cmidrule{1-4}
    W4A4 & $\times$     & $\times$     & 1.9382 \\
    W4A4 & $\checkmark$ & $\times$     & \textbf{1.9304} \\
    W4A4 & $\checkmark$ & $\checkmark$ & 1.9315 \\
    \bottomrule
  \end{tabular}
\end{minipage}\par

\paragraph{Why does activation-side correction matter more?}
A key difference is the position in the computation graph.
The input to an activation quantizer is an intermediate activation, so its input-gradient bias continues to backpropagate through the main computation path
to upstream modules, including the RMSNorms analyzed in Sec.~\ref{sec:analysis-gradient-propagation}.
Consequently, a small systematic bias can propagate to persistent upstream parameters and accumulate over training.
In contrast, a weight-quantizer correction acts directly on the
corresponding master-weight gradient, without propagating through the 
upstream network.
This distinction may help explain the different empirical effects.
We leave causal characterizations of this asymmetry to future work.

%% file: sections/appendix/experiments_more.tex
\section{More Detailed Experimental Results}
\subsection{Additional MoE-94B Base-Model Evaluation Results}
\label{app:benchmark-se}

\begin{table}[t]
  \centering
  \caption{MoE-94B benchmark gains over standard W4A4 in percentage
    points (mean difference and paired-bootstrap SE). SE is the standard deviation of the mean gain under paired resampling of questions within each benchmark. }
  \label{tab:94b-se}
  \small
  \setlength{\heavyrulewidth}{0.9pt}
  \begin{tabular*}{\linewidth}{@{\extracolsep{\fill}}lccc@{}}
  \toprule
  \textbf{MoE-94B} & \textbf{Text-only (13)} & \textbf{Multimodal (8)} & \textbf{Overall (21)}\\
  \midrule
  \ourname{} vs.\ W4A4 (mean gain, pp) & $\mathbf{+0.59}$ & $\mathbf{+0.85}$ & $\mathbf{+0.69}$\\
  Paired-bootstrap SE (pp) & $0.30$ & $0.40$ & $0.24$\\
  \bottomrule
  \end{tabular*}
  \end{table}

\begin{table}[t]
  \centering
  \caption{MoE-94B validation loss on the 22 Pile subsets. Parentheses show the percentage of the W4A4 loss gap to W8A8 recovered by \ourname.}
  \label{tab:pile-subsets}
  \footnotesize
  \setlength{\tabcolsep}{3pt}
  \renewcommand{\arraystretch}{1.08}
  \setlength{\heavyrulewidth}{0.9pt}
    \begin{tabular*}{\linewidth}{
      @{\extracolsep{\fill}}
      lrc
      @{\extracolsep{0pt}\hspace{0.6em}}
      |
      @{\hspace{0.6em}}
      l
      @{\extracolsep{\fill}\hspace{2\tabcolsep}}
      rc
      @{}
    }
    \toprule
    \shortstack{\textbf{Subset}\\\vphantom{{\scriptsize\textbf{(Gap-to-W8A8 closed \%)}}}} & \shortstack{\textbf{W4A4}\\\vphantom{{\scriptsize\textbf{(Gap-to-W8A8 closed \%)}}}} & \shortstack{\textbf{W4A4 w/ \ourname}\\{\scriptsize\textbf{(Gap-to-W8A8 closed \%)}}} & \shortstack{\textbf{Subset}\\\vphantom{{\scriptsize\textbf{(Gap-to-W8A8 closed \%)}}}} & \shortstack{\textbf{W4A4}\\\vphantom{{\scriptsize\textbf{(Gap-to-W8A8 closed \%)}}}} & \shortstack{\textbf{W4A4 w/ \ourname}\\{\scriptsize\textbf{(Gap-to-W8A8 closed \%)}}} \\
    \midrule
    ArXiv        & 1.4424 & \textbf{1.4384} (30.5\%) & OpenSubtitles  & 2.3393 & \textbf{2.3368} (17.9\%) \\
    BookCorpus2  & 2.3987 & \textbf{2.3931} (32.4\%) & OpenWebText2   & 2.2422 & \textbf{2.2371} (32.9\%) \\
    Books3       & 2.3884 & \textbf{2.3819} (35.1\%) & PhilPapers     & 2.0912 & \textbf{2.0871} (30.1\%) \\
    DM Math      & 1.1933 & \textbf{1.1917} (36.4\%) & Pile-CC        & 2.3113 & \textbf{2.3076} (25.9\%) \\
    Enron        & 2.1040 & \textbf{2.1015} (20.2\%) & PubMed Abs.    & 1.9788 & \textbf{1.9760} (21.5\%) \\
    EuroParl     & 1.7085 & \textbf{1.7061} (14.5\%) & PubMed Central & 1.5661 & \textbf{1.5621} (34.2\%) \\
    FreeLaw      & 1.6274 & \textbf{1.6237} (24.7\%) & StackExchange  & 1.6000 & \textbf{1.5962} (53.5\%) \\
    GitHub       & 0.6697 & \textbf{0.6673} (17.4\%) & USPTO          & 1.8590 & \textbf{1.8544} (35.7\%) \\
    Gutenberg    & 2.3332 & \textbf{2.3277} (24.8\%) & Ubuntu IRC     & 2.0117 & \textbf{2.0078} (17.4\%) \\
    HackerNews   & 2.4412 & \textbf{2.4366} (30.3\%) & Wikipedia (en) & 1.9844 & \textbf{1.9805} (24.5\%) \\
    NIH ExPorter & 2.2173 & \textbf{2.2137} (29.5\%) & YouTubeSub     & 1.7672 & \textbf{1.7653} (14.5\%) \\
    \bottomrule
  \end{tabular*}
\end{table}

\begin{figure}[t!]
  \centering
  \input{figures/tex/nvfp4}
\end{figure}

We estimate the standard error of the score difference between
\ourname and standard W4A4 by resampling questions with
replacement within each benchmark (Tab.~\ref{tab:94b-se}). This measures test-set
uncertainty for fixed checkpoints. Across the 21 benchmarks, \ourname improves the average score over
standard W4A4 by 0.69 percentage points (pp), more than twice the paired-bootstrap standard error. On the Pile validation dataset, TetraBack lowers loss on all 22 subsets (Tab.~\ref{tab:pile-subsets}).

\subsection{NVFP4 Training}
\label{app:nvfp4}

We repeat the MoE-3B experiments in
Sec.~\ref{sec:sec_background_and_problem} using
NVFP4~\citep{nvfp4format} in place of MXFP4.
We simulate NVFP4 quantization and de-quantization in the
forward pass and use BF16 backward computation. NVFP4 uses groups of $16$ E2M1 elements with an E4M3 group scale and a shared FP32 tensor scale. As in MXFP4, the correction aggregates contributions
from all elements in the group and is applied only to
the absolute-maximum element with a scale-gradient surrogate 
(Fig.~\ref{fig:ablation-nvfp4}(a)). 

As shown in Fig.~\ref{fig:ablation-nvfp4}, standard NVFP4 W4A4
training exhibits the same optimization drift observed
in MXFP4 training.
Relative to W4A16, MoE output RMS and Pre-FFN Norm
weight RMS increase by approximately $250\%$ and
$54\%$, respectively.
\ourname brings both within $5\%$ of their W4A16
counterparts and reduces training loss from $1.9269$
to $1.9239$, recovering $36.1\%$ of the loss gap
to W4A16 and $21.8\%$ of the gap to BF16.

%% file: figures/tex/nvfp4.tex
\includegraphics[width=\linewidth]{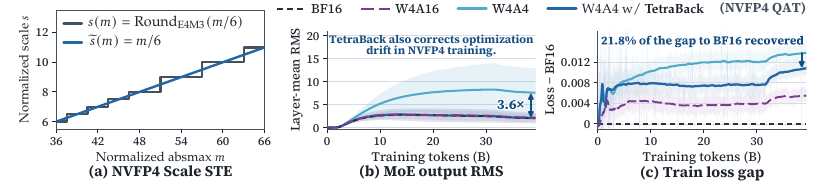}
\caption{
Transferring \ourname to NVFP4 training on MoE-3B. \textbf{(a)} differentiable surrogate for scale factor. \textbf{(b,c)} \ourname{} effectively corrects optimization and reduces train-loss gap.}
\label{fig:ablation-nvfp4}

%% file: sections/appendix/analysis_correction_on_norm.tex
\begin{figure}[t]
    \centering
    \includegraphics[width=.95\linewidth]{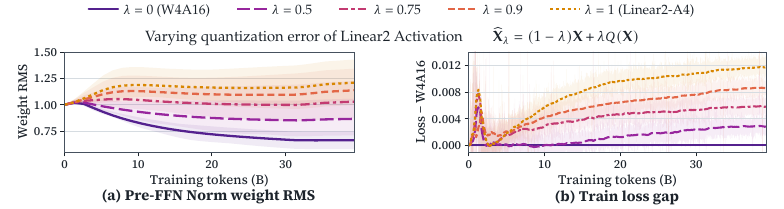}
    \caption{Varying the \texttt{Linear2} activation-quantization
    error in MoE-3B without \ourname correction. Larger error produces greater Pre-FFN Norm scale elevation and a larger training-loss gap relative to $\lambda=0$.
    Linear1 activations and all other precision settings are unchanged.}
    \label{fig:error-interpolation-norm-loss}
\end{figure}

\section{More Analysis on the Effect of \ourname on W4A4 Training}
\label{sec:app_sec_more_analysis_effect_TetraBack}

\begin{figure}[t]
 \centering
 \includegraphics[width=\linewidth]{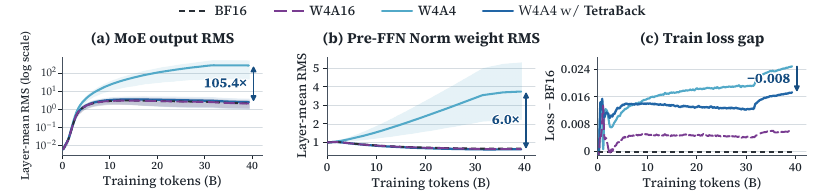}
 \caption{MoE-3B training with unclamped SwiGLU.
 (a) MoE output RMS; (b) Pre-FFN Norm weight RMS;
 (c) loss gap to the unclamped BF16 run.
 Shading shows $\pm1$ layer-wise SD. }
 \label{fig:review-no-clamp}
\end{figure}

\begin{table}[t]
  \centering
  \caption{MXFP4 training across architectures and quantization settings.
    Parentheses show the percentage of the W4A4 loss gap to W4A16
    recovered, computed from unrounded losses. The lowest W4A4 loss
    in each row is \textbf{bold}.}
  \label{tab:additional-architectures}
  \begingroup
  \fontsize{9.5}{11.5}\selectfont
  \definecolor{archRef}{HTML}{EFEFEF}
  \definecolor{archBase}{HTML}{EAF5FB}
  \definecolor{archFull}{HTML}{D4EAF7}
  \definecolor{archGroup}{HTML}{F9F9F9}
  \definecolor{archRule}{HTML}{D2D5D8}

  \setlength{\tabcolsep}{5pt}
  \renewcommand{\arraystretch}{1.20}
  \setlength{\aboverulesep}{0pt}
  \setlength{\belowrulesep}{0pt}
  \setlength{\extrarowheight}{0.8pt}

  \newcommand{\archloss}[2]{%
    #1\,{\fontsize{8.5}{10}\selectfont $(#2\%)$}%
  }
  \newcommand{\archgroup}[1]{%
    \multicolumn{2}{>{\columncolor{archGroup}}l}{%
      \rule[-3.5pt]{0pt}{16pt}%
      \textit{#1}%
    } & & & \\
  }
  \newcommand{\archsep}{%
    \arrayrulecolor{archRule}%
    \specialrule{0.35pt}{0pt}{0pt}%
    \arrayrulecolor{black}%
  }

  \begin{tabularx}{\linewidth}{
    >{\raggedright\arraybackslash}X
    l
    >{\columncolor{archRef}}c
    >{\columncolor{archBase}}c
    >{\columncolor{archFull}}c
  }
    \toprule
    \rule[-3.5pt]{0pt}{17pt}
    \textbf{Model} & \textbf{Loss} $\downarrow$
      & \textbf{W4A16} & \textbf{W4A4}
      & \textbf{W4A4} w/ \ourname \\
    \midrule

    \archgroup{FFN quantization}
    \archsep
    \multirow{2}{*}{Llama 3.2 {\small (1.24B dense)}}
      & Train & 2.0724 & 2.1110
      & \archloss{\textbf{2.0895}}{55.6} \\
      & Eval & 2.1835 & 2.2225
      & \archloss{\textbf{2.1991}}{60.0} \\
    \archsep
    \multirow{2}{*}{Qwen3 MoE {\small (3.02B-A0.47B)}}
      & Train & 2.0686 & 2.0930
      & \archloss{\textbf{2.0835}}{38.8} \\
      & Eval & 2.1905 & 2.2162
      & \archloss{\textbf{2.2054}}{42.2} \\
    \archsep
    \multirow{2}{*}{OLMo2 {\small (1.60B dense)}}
      & Train & 2.1945 & 2.2093
      & \archloss{\textbf{2.2061}}{21.7} \\
      & Eval & 2.3104 & 2.3221
      & \archloss{\textbf{2.3185}}{31.2} \\

    \midrule
    \archgroup{Routed FFN + attention Q/K/V/O quantization}
    \archsep
    \multirow{2}{*}{MoE-3B {\small (3.20B-A0.80B)}}
      & Train & 1.9254 & 1.9475
      & \archloss{\textbf{1.9403}}{32.5} \\
      & Pile & 2.4818 & 2.5073
      & \archloss{\textbf{2.4985}}{34.3} \\
    \bottomrule
  \end{tabularx}
  \endgroup
\end{table}

\subsection{Does the Optimization Shift Strengthen with Quantization Error?}
\label{sec:app-error-strength}

As shown in Sec.~\ref{sec:analysis-gradient-propagation}, the 
gradient correction at the Linear layer input quantizers back-propagates upstream and contributes to the gradients at the same-layer Pre-FFN Norm; this propagated correction mainly \textit{counteracts} the abnormal scale-growth tendency observed in standard W4A4 training, as described in Sec.~\ref{sec:sec_background_and_problem}. 

This contribution is stronger for \texttt{Linear2}, whose activation quantization also induces a larger Norm shift and training-loss gap, as shown in Sec.~\ref{sec:analysis-gradient-propagation}.
We therefore vary the quantization error at the \texttt{Linear2} input to
examine how the optimization shift depends on the error magnitude:
\begin{equation}
    \widehat{\Xv}_{\lambda}=(1-\lambda)\Xv+\lambda Q(\Xv),
    \qquad \lambda\in\{0,0.5,0.75,0.9,1\}.
    \label{eq:app-error-interpolation}\nonumber
\end{equation}
Here $\lambda$ controls the fraction of quantization error retained. Weights remain MXFP4, and \texttt{Linear1}
activations remain BF16. Thus $\lambda=0$ recovers W4A16, whereas
$\lambda=1$ quantizes only the \texttt{Linear2} activation input, rather
than both Linear inputs as in the full W4A4 setting. The identity
backward estimator is retained, and scale-path correction is disabled in this experiment.

As $\lambda$ increases, both the Pre-FFN Norm shift and the training-loss gap increase (Fig.~\ref{fig:error-interpolation-norm-loss}). This demonstrates that the strength of the optimization bias grows with the quantization error.

\begin{figure}[t]
    \centering
    \includegraphics[width=\linewidth]{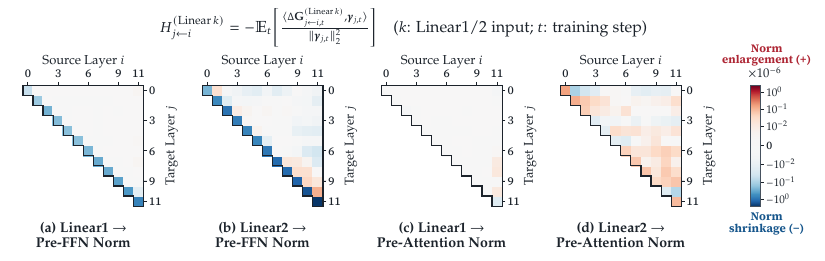}
    \caption{Layer-wise propagation of a single-source correction in MoE-3B, averaged over 500 steps of one training trajectory. The effect is measured by Eq.~\eqref{eq:app-correction-radial}.}
    \label{fig:app-linear-norm-influence}
\end{figure}

\subsection{Does the Drift Persist across Architectures
and Quantization Settings?}
\label{app:additional-architectures}

\paragraph{SwiGLU clamping.}
Since the model architectures in the main experiments adopt the SwiGLU Clamp from DeepSeek-V4 \citep{deepseekai2026deepseekv4highlyefficientmilliontoken} which clamps the SwiGLU operands to ensure the \texttt{Linear2} inputs are bounded, we conduct additional experiments on MoE-3B models with ordinary, non-clamped SwiGLU. The data, optimizer, and 30k-step schedule setting are unchanged. Quantization remains confined to routed experts, with BF16 backward computation.

The optimization bias is \textit{even worse} without clamping
(Fig.~\ref{fig:review-no-clamp}) compared with enabling clamping (in Sec.~\ref{sec:sec_background_and_problem}). Without gradient correction, standard W4A4 reaches $\sim 10^2\times$ the MoE output RMS and $\sim 6\times$ the Pre-FFN Norm weight RMS of the W4A16 and BF16 baselines. With \ourname{}, this abnormal growth is curbed and the W4A4 training trajectories are recovered close to the baselines.
\ourname{} also lowers the training loss, reducing the gap to the W4A16 and BF16 baselines.
These results extend its effectiveness to architectures with
unclamped SwiGLU.

\paragraph{Additional architectures.}
We further train models following the Llama~3.2
\citep{meta2024llama32}, Qwen3
\citep{yang2025qwen3technicalreport}, and OLMo2
\citep{olmo20252olmo2furious} architectures,
retaining our pretraining data and tokenizer.
We train each model for approximately $20$B tokens. 
We apply MXFP4
quantization to the FFNs from scratch.

We observe that standard W4A4 training exhibits similar optimization drift
across all three architectures.
Relative to W4A16, layer-mean FFN output RMS increases
by $261$--$1{,}736\%$, and FFN Norm weight RMS increases
by $27$--$104\%$.
\ourname brings these quantities within $16\%$ and
$5.2\%$ of their W4A16 counterparts, respectively.
For OLMo2, we measure the Norm weights at the FFN
branch output. As shown in Tab.~\ref{tab:additional-architectures}, \ourname recovers $31.2$--$60.0\%$ of the evaluation
loss gap to W4A16.

\vspace{-5pt}
\paragraph{Attention projection quantization.}
On MoE-3B, we additionally quantize the attention
query, key, value, and output projections,
applying the corresponding gradient correction
to all quantized activations.
We retain the original $30{,}000$-step training schedule
($39.3$B tokens).

With attention projections also quantized, the drift
extends to the Pre-Attention Norm weights.
Relative to W4A16, standard W4A4 increases layer-mean
Pre-Attention Norm weight RMS, Pre-FFN Norm weight RMS,
and MoE output RMS by approximately $21\%$, $111\%$,
and $490\%$, respectively.
\ourname brings all three within $9\%$ of their
W4A16 counterparts and recovers $32.5\%$ of the
training-loss gap and $34.3\%$ of the Pile validation
loss gap (Tab.~\ref{tab:additional-architectures}).

\subsection{What is the Backpropagated Effect of the Gradient Correction?}
\label{sec:app-correction-propagation}

We extend Sec.~\ref{sec:analysis-gradient-propagation} to both Pre-FFN and Pre-Attention Norms. 
On an uncorrected W4A4 training trajectory, we enable the correction at one Linear input at a time and trace its effect on upstream Norm gradients.
Following notation in Sec.~\ref{sec:analysis-gradient-propagation}, $\mathbf X_i$ is the selected Linear input in source layer $i$, and $\boldsymbol\gamma_j$ is the selected
Norm weight in target layer $j$. The local correction propagates as
\[
\Delta \mathbf G_{j\leftarrow i}
=
\left(
\frac{
\partial\,\operatorname{vec}(\mathbf X_i)
}{
\partial\,\boldsymbol\gamma_j^{\top}
}
\right)^{\!\top}
\operatorname{vec}(\Delta \mathbf G_{\mathbf X_i}),\]
where $\Delta \mathbf G_{\mathbf X_i}$ is the correction term described in Sec.~\ref{sec:analysis-gradient-propagation}.
We then use the same metric in Sec.~\ref{sec:analysis-gradient-propagation} to measure the correction effect:
\begin{equation}
    H_{j\leftarrow i}
    =-\mathbb{E}_t\left[
    \frac{\left\langle\Delta\mathbf G_{j\leftarrow i,t},
          \boldsymbol\gamma_{j,t}\right\rangle}
         {\|\boldsymbol\gamma_{j,t}\|_2^2}
    \right].
    \label{eq:app-correction-radial}
\end{equation}

Here $\mathbb E_t$ averages over steps 2000--2499 of the 30k-step training schedule. Negative $H$ indicates a tendency toward Norm scale \textit{shrinkage} under gradient descent.

Both Linear inputs contribute shrinkage-directed gradients to
their same-layer Pre-FFN Norm, counteracting the abnormal scale
growth observed in Sec.~\ref{sec:sec_background_and_problem}.
The contribution is larger for \texttt{Linear2}.
Pre-Attention Norm responses are weaker and have mixed signs, consistent with the absence of scale growth in these Norms under FFN-only W4A4 quantization (Sec.~\ref{sec:sec_background_and_problem}).
The strongest effect is therefore localized to the Norm immediately preceding the quantized FFN.

\subsection{The Complete Group-wise Chain Rule for Microscaling}
\label{app:groupwise-backward}

Here, we expand the comparison in
Sec.~\ref{sec:sec4_solution_tetraBack} between 
the activation backward in \citet{hu2025elucidatingdesignspacefp4} 
and the complete group-wise chain rule used by \ourname.
We focus on activation quantization; the distinction between
activation- and weight-side corrections is discussed in
App.~\ref{app:activation-vs-weight-correction}.

\vspace{-5pt}
\paragraph{The incomplete group-wise chain rule in \citet{hu2025elucidatingdesignspacefp4}.}
In Sec.~2 (``A common framework for FP4 training'') of
\citet{hu2025elucidatingdesignspacefp4}, they derive
$\partial\widehat X_{g,j}/\partial X_{g,j}$
in Proposition~1, expressed here in our notation.
The loss-gradient formula after that proposition corresponds to a per-group form:
\begin{equation}
\label{eq:hu-elementwise-loss-gradient}
    \frac{\partial\Lc}{\partial\Xv_g}
    \approx
    \frac{\partial\Lc}{\partial\widehat{\Xv}_g}
    \mathbin{\textcolor{red}{\odot}}
    \left(
        \frac{\partial\widehat X_{g,j}}{\partial X_{g,j}}
    \right)_{j=0}^{31}.
\end{equation}
The error is the Hadamard product: it pairs each output
gradient only with the derivative of that output with
respect to its corresponding input.
An input also affects other outputs through the shared
scale, and those contributions are missing.
Thus, the issue is the loss-gradient expression after
Proposition~1, rather than the individual derivative
in the proposition.

For a nonzero group, the quantized-dequantized output is
$\widehat X_{g,i}
=S_g\operatorname{Round}_{\mathrm{E2M1}}(X_{g,i}/S_g)$,
where $S_g$ depends on $M_g=\max_i|X_{g,i}|$.
Their elementwise loss-gradient expression retains only
the first of the following scale paths:
\begin{align*}
\text{\itshape \citet{hu2025elucidatingdesignspacefp4}:}\qquad
&X_{g,j}\to M_g\to S_g\to\widehat X_{g,j},
\\
\text{\itshape \textbf{\ourname} (ours):}\qquad
&X_{g,j}\to M_g\to S_g\to
\widehat{\Xv}_g=\{\widehat X_{g,i}\}_{i=0}^{31}.
\end{align*}
The complete backward must include every output reached
through $S_g$.
The standard matrix-wise STE, commonly used in MXFP4/NVFP4
training recipes~\citep{nvfp4training,cim2026pretraininglargelanguagemodels_mxfp4_amd,tetrajetv2,quartetii},
omits the scale path entirely.
Keeping the fixed-scale derivative explicit, the three
backward estimates are
\begin{alignat}{2}
\left(\frac{\partial\Lc}{\partial X_{g,j}}\right)_{\mathrm{STE}}
&\approx
\frac{\partial\Lc}{\partial\widehat X_{g,j}}
\left.\frac{\partial\widehat X_{g,j}}{\partial X_{g,j}}\right|_{S_g}
&\quad&
\textcolor{red}{\times\!\times\;\text{No scale path}}
\notag
\\[3pt]
\left(\frac{\partial\Lc}{\partial X_{g,j}}\right)_{\mathrm{diag}}
&\approx
\frac{\partial\Lc}{\partial\widehat X_{g,j}}
\left.\frac{\partial\widehat X_{g,j}}{\partial X_{g,j}}\right|_{S_g}
+
\frac{\partial\Lc}{\partial\widehat X_{g,j}}
\frac{\partial\widehat X_{g,j}}{\partial S_g}
\frac{\partial S_g}{\partial X_{g,j}}
&\quad&
\textcolor{red}{\times\;\text{Incomplete}}
\notag
\\[3pt]
\left(\frac{\partial\Lc}{\partial X_{g,j}}\right)_{\mathrm{full}}
&\approx
\frac{\partial\Lc}{\partial\widehat X_{g,j}}
\left.\frac{\partial\widehat X_{g,j}}{\partial X_{g,j}}\right|_{S_g}
+
\left(
\sum_{i=0}^{31}
\frac{\partial\Lc}{\partial\widehat X_{g,i}}
\frac{\partial\widehat X_{g,i}}{\partial S_g}
\right)
\frac{\partial S_g}{\partial X_{g,j}}
&\quad&
\textcolor{green!45!black}{\checkmark\;\text{Complete (ours)}}
\label{eq:full-chain-rule-comparison}
\end{alignat}
Here,
$\left.\partial\widehat X_{g,j}/\partial X_{g,j}\right|_{S_g}$
means differentiating with respect to $X_{g,j}$ while holding
$S_g$ fixed at its forward value.
It isolates the direct path, which is common to all three
expressions; the additional terms account for the input
dependence of $S_g$.
Here, $\mathrm{STE}$, $\mathrm{diag}$, and $\mathrm{full}$
denote the standard STE, the diagonal-only correction
corresponding to \citet{hu2025elucidatingdesignspacefp4}, and \ourname,
respectively.

\paragraph{Backward rules used in the comparison.}
Following App.~\ref{app:tetraback_derivation}, we compare all three
variants using an identity STE for E2M1 rounding under
truncation-free scaling:
\begin{align*}
\left.\frac{\partial\widehat X_{g,j}}{\partial X_{g,j}}\right|_{S_g}
=\operatorname{Round}'_{\mathrm{E2M1}}
\!\left(\frac{X_{g,j}}{S_g}\right)
\approx 1,
\qquad
\frac{\partial\widehat X_{g,i}}{\partial S_g}
\approx\frac{\widehat X_{g,i}-X_{g,i}}{S_g}.
\end{align*}
Following Sec.~\ref{sec:sec4_solution_tetraBack}, both correction variants also use
$\widetilde S_g'(M_g)=1/4.5$ and
$j_g^*=\operatorname*{arg\,max}_i|X_{g,i}|$,
selecting the first maximizing element at a tie.
The full backward in Eq.~\eqref{eq:full-chain-rule-comparison}
then recovers Eq.~\eqref{eq:tetraback_closed_form}, whereas
the diagonal-only backward omits
\[
\begin{aligned}
\left(\frac{\partial\Lc}{\partial X_{g,j}}\right)_{\mathrm{full}}
-\left(\frac{\partial\Lc}{\partial X_{g,j}}\right)_{\mathrm{diag}}
=
\frac{\mathbf{1}\{j=j_g^*\}\operatorname{sign}(X_{g,j})}{4.5S_g}
\sum_{\substack{i=0\\i\ne j}}^{31}
\frac{\partial\Lc}{\partial\widehat X_{g,i}}
(\widehat X_{g,i}-X_{g,i}).
\end{aligned}
\]
Both corrections act only on the abs-max input, but their values generally
differ: the full correction aggregates contributions
from all outputs in the group, whereas the diagonal-only correction
uses only the corresponding output.
\begin{table}[t]
  \centering
  \caption{MoE-3B results of gradient-correction ablation over three pretraining seeds (mean $\pm$ SD).
    Parentheses show the percentage of the W4A4 loss gap to W4A16
    recovered, computed per seed from unrounded losses.
    The best W4A4 means are \textbf{bold}.}
  \label{tab:groupwise-multiseed}
  \begingroup
  \fontsize{9}{10.5}\selectfont
  \definecolor{seedRef}{HTML}{EFEFEF}
  \definecolor{seedBase}{HTML}{EAF5FB}
  \definecolor{seedDiag}{HTML}{DFF0F9}
  \definecolor{seedFull}{HTML}{D4EAF7}
  \setlength{\tabcolsep}{2.5pt}
  \renewcommand{\arraystretch}{1.16}
  \newcommand{\seedscore}[2]{$#1\,{\scriptstyle\pm\,#2}$}
  \newcommand{\seedloss}[4]{%
    \begin{tabular}[c]{@{}c@{}}
      \seedscore{#1}{#2}\\[-1pt]
      {\scriptsize $(#3\pm#4\%)$}
    \end{tabular}%
  }
  \begin{tabularx}{\linewidth}{>{\raggedright\arraybackslash}Xcccccc}
    \toprule
    \multirow{2}{*}{\textbf{Method}}
      & \multicolumn{2}{c}{\textbf{Loss $\downarrow$ (Gap Recovery (\%) $\uparrow$)}}
      & \multicolumn{4}{c}{\textbf{Zero-shot accuracy (\%)} $\uparrow$} \\
    \cmidrule(lr){2-3}\cmidrule(lr){4-7}
      & Train & Pile val. & HellaSwag & ARC-Easy & ARC-Challenge & Avg. \\
    \midrule
    \rowcolor{seedRef}
    W4A16
      & \seedscore{1.9181}{0.0021} & \seedscore{2.4732}{0.0028}
      & \seedscore{53.55}{0.17} & \seedscore{67.10}{0.92}
      & \seedscore{38.51}{1.37} & \seedscore{53.05}{0.79} \\
    \rowcolor{seedBase}
    W4A4
      & \seedscore{1.9377}{0.0015} & \seedscore{2.4975}{0.0022}
      & \seedscore{52.26}{0.44} & \seedscore{66.26}{0.55}
      & \seedscore{36.80}{0.43} & \seedscore{51.77}{0.11} \\
    \rowcolor{seedDiag}
    W4A4 w/ Diag.\ Corr.
      & \seedloss{1.9356}{0.0024}{10.76}{4.28}
      & \seedloss{2.4935}{0.0042}{16.06}{8.49}
      & \seedscore{52.38}{0.29} & \seedscore{65.81}{0.74}
      & \seedscore{37.06}{0.69} & \seedscore{51.75}{0.15} \\
    \rowcolor{seedFull}
    W4A4 w/ \ourname
      & \seedloss{\mathbf{1.9289}}{0.0027}{\mathbf{44.50}}{4.72}
      & \seedloss{\mathbf{2.4855}}{0.0030}{\mathbf{48.85}}{6.52}
      & \seedscore{\mathbf{52.93}}{0.18} & \seedscore{\mathbf{66.68}}{0.14}
      & \seedscore{\mathbf{37.43}}{0.26} & \seedscore{\mathbf{52.35}}{0.08} \\
    \bottomrule
  \end{tabularx}
  \endgroup
\end{table}

\paragraph{Controlled ablation.}
We compare the three backward variants in MoE-3B training, using identical MXFP4 forward quantization and training settings. Weight quantization retains the standard STE.
The corrections use the matched backward rules above;
W4A16 provides the activation-unquantized reference.
This isolates cross-element aggregation, rather than
reproducing the full recipe of
\citet{hu2025elucidatingdesignspacefp4}. 

We evaluate zero-shot accuracy on HellaSwag~\citep{zellers-etal-2019-hellaswag}
and the Easy and Challenge sets of ARC~\citep{clark2018arc}
using token-normalized scores.
For each of the three pretraining seeds, \ourname lowers training
and Pile validation losses and improves mean accuracy across the
three tasks over both standard W4A4 and the diagonal-only correction
(Tab.~\ref{tab:groupwise-multiseed}).
Compared with the diagonal-only correction, \ourname recovers
$4.1\times$ as much of the training-loss gap to W4A16 and
$3.0\times$ as much of the Pile loss gap.

\begin{figure}[!t]
    \centering
    \includegraphics[width=\linewidth]{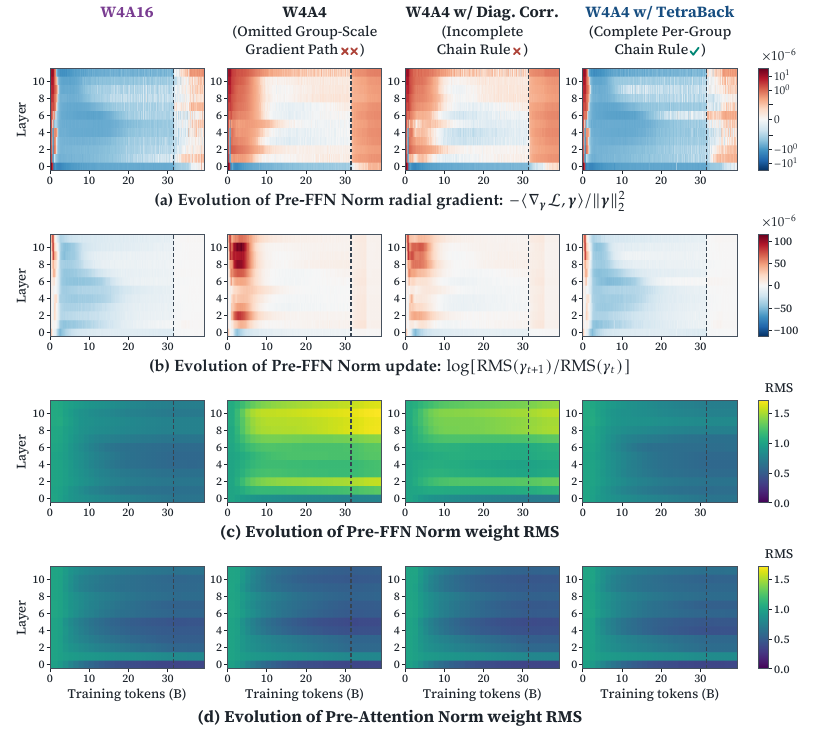}
    \caption{Layer-wise Norm dynamics in MoE-3B under W4A16,
    standard W4A4, diagonal-only correction according to~\citet{hu2025elucidatingdesignspacefp4}, and \ourname. All four settings use FFN-only quantization.
    (a) Pre-FFN Norm radial gradients;
    (b) actual log-RMS updates;
    (c) Pre-FFN Norm weight RMS;
    (d) Pre-Attention Norm weight RMS.
    Each cell in (a,b) averages 100 consecutive steps at one layer.
    Dashed lines mark the start of learning-rate decay.}
    \label{fig:app-radial-layer-tokens}
\end{figure}

\paragraph{Norm gradients and update dynamics.}
Following Sec.~\ref{sec:sec4_solution_tetraBack}, for Norm
weights $\boldsymbol\gamma_{\ell,t}$ and their gradients
$\mathbf G_{\ell,t}$ at layer $\ell$ and step $t$, we measure
\[
r_{\ell,t}
=-\frac{\langle\mathbf G_{\ell,t},\boldsymbol\gamma_{\ell,t}\rangle}
{\|\boldsymbol\gamma_{\ell,t}\|_2^2},
\qquad
u_{\ell,t}
=\log\frac{\operatorname{RMS}(\boldsymbol\gamma_{\ell,t+1})}
{\operatorname{RMS}(\boldsymbol\gamma_{\ell,t})}.
\]
Positive $r_{\ell,t}$ indicates a gradient-descent tendency
toward Norm weight growth; positive $u_{\ell,t}$ records actual
growth after the optimizer step.
Negative values indicate shrinkage.

Fig.~\ref{fig:app-radial-layer-tokens} tracks these metrics
and Norm scales throughout the training of MoE-3B ($39.32$B tokens).
Both the standard STE and diagonal-only correction retain
outward gradient tendencies and elevated Pre-FFN Norm scales
across layers.
\ourname brings the gradients, actual updates, and Norm scales
closer to W4A16, while Pre-Attention Norm scales remain
similar across variants, which is consistent with the phenomenon in Sec.~\ref{sec:app-correction-propagation}.
Thus, the incomplete scale correction leaves substantial
Norm drift in this setting.

\subsection{Layer-wise Norm Dynamics Across Model Scales}
\label{app:model-scale-norm-dynamics} 

\begin{figure}[t]
    \centering
    \includegraphics[width=\linewidth,height=.90\textheight,keepaspectratio]{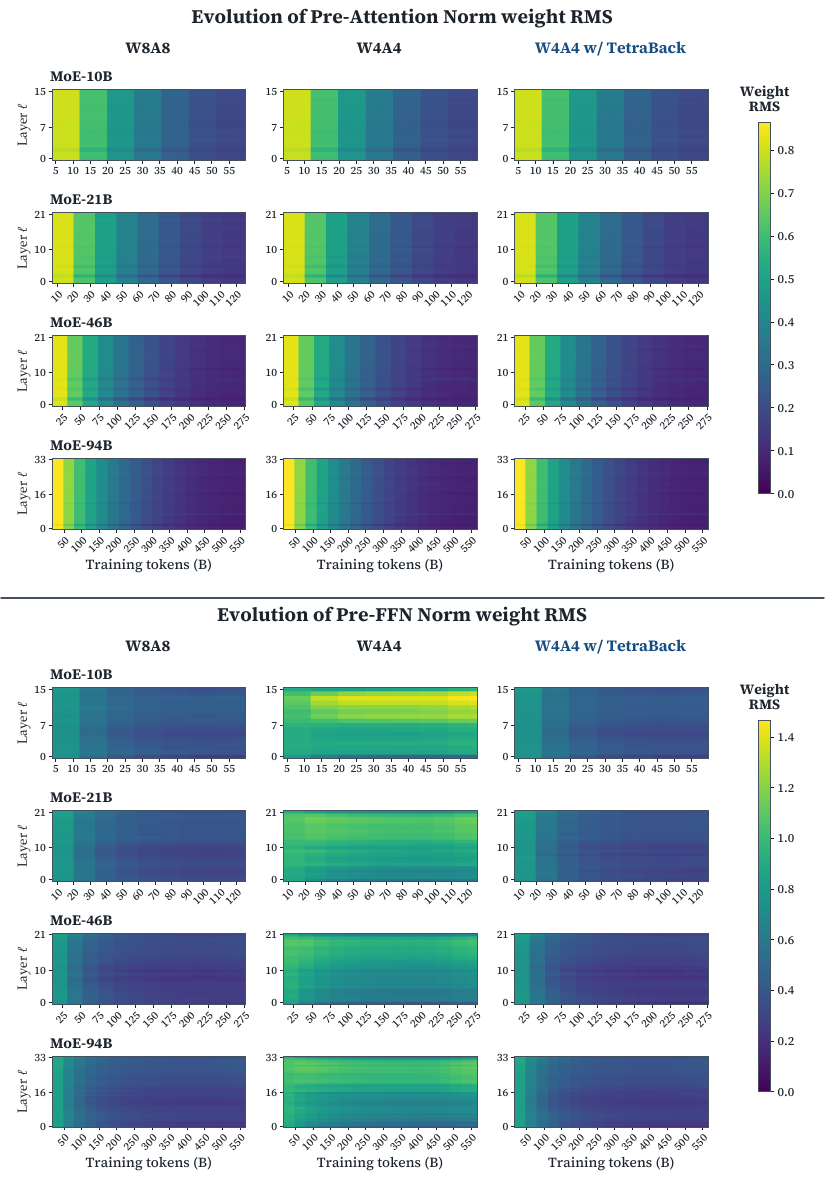}
    \caption{Pre-Attention Norm and Pre-FFN Norm weight RMS across layers and training tokens. Rows show 10B, 21B, 46B, and 94B; columns show W8A8, W4A4, and
    W4A4 with \ourname{}. All three settings use FFN-only quantization.
    Color scales are linear and shared within each block.
    Cells show recorded checkpoints, without value interpolation.}
    \label{fig:app-cross-scale-norm}
\end{figure}

We extend the Norm-scale analysis in
Fig.~\ref{fig:app-radial-layer-tokens} from MoE-3B to the
text-only 10B, 21B, and 46B models and the multimodal 94B model.
Fig.~\ref{fig:app-cross-scale-norm} compares both Pre-Attention
and Pre-FFN Norm weight RMS across layers and training checkpoints.
W8A8 serves as a higher-precision reference, while the two
W4A4 settings isolate the effect of the backward correction.

Across the FFN-only quantization experiments, Pre-Attention Norm weight RMS follows
similar trajectories in all three settings.
In contrast, standard W4A4 produces persistently elevated
Pre-FFN Norm weight RMS across layers, while \ourname{}
brings these trajectories closer to W8A8.
This extends the pattern observed in MoE-3B: the abnormal
Norm-scale growth remains concentrated before the quantized
FFNs, and the correction is effective across scales.

%% file: sections/appendix/tetraback_pseudocode.tex
\clearpage
\section{Pseudocode for \ourname}
\label{app:tetraback-pseudocode}

We consider an MXFP4 linear layer with input
$\Xv\in\mathbb{R}^{m\times k}$ and weight matrix
$\Wv\in\mathbb{R}^{n\times k}$.
We quantize both operands as in App.~\ref{app:mxfp4_details}.
Only activations receive the gradient correction in
Eq.~\eqref{eq:app_tetraback_sparse_form}.
Weights use the standard matrix-wise STE.

\begingroup
\newcommand{\tbcode}[1]{{\small\ttfamily #1}}
\newcommand{\tbmath}[1]{{\small\color{black!85}$#1$}}
\newcommand{\tbhead}[1]{{\bfseries\color{termcontrast}#1}}
\newcommand{\tbind}{\hspace*{1.5em}}
\renewcommand{\arraystretch}{1.55}

\paragraph{Forward pass.}
We split each row into groups of $32$ consecutive input features.
Reductions retain the last dimension for broadcasting.
We round to the nearest E2M1 value, with ties to even.
The scale floor of $2^{-126}$ prevents division by zero.

\noindent
\begin{tabular*}{\linewidth}{@{}l@{\extracolsep{\fill}}r@{}}
  \toprule
  \tbhead{MXFP4 quantization}
    & \tbhead{Group $g$}\\
  \midrule
  \tbcode{def quantize(x):}
    & \tbmath{\texttt{x}=\Xv_g=\{X_{g,i}\}_{i=0}^{31}}\\
  \tbcode{\tbind m = amax(abs(x), dim=-1)}
    & \tbmath{M_g=\max_i|X_{g,i}|}\\
  \tbcode{\tbind s = pow2ceil(clamp\_min(m / 6, 2**(-126)))}
    & \tbmath{S_g=\operatorname{Pow2Ceil}
        \bigl(\max(M_g/6,2^{-126})\bigr)}\\
  \tbcode{\tbind xq = s * round\_e2m1(x / s)}
    & \tbmath{\widehat X_{g,i}
        =S_g\operatorname{Round}_{\mathrm{E2M1}}
        (X_{g,i}/S_g)}\\
  \tbcode{\tbind return xq, s}
    & \tbmath{(\widehat{\Xv}_g,S_g)}\\
  \bottomrule
\end{tabular*}

\paragraph{Backward pass.}
We use MidSTE with $\widetilde S'_g(M_g)=1/4.5$ (see App.~\ref{sec:app_analysis-surrogate} for detailed analysis).
All $32$ elements contribute to the inner product, but only the first
element attaining the absolute maximum receives the correction.

\noindent
\begin{tabular*}{\linewidth}{@{}l@{\extracolsep{\fill}}r@{}}
  \toprule
  \tbhead{\ourname for activation gradients}
    & \tbhead{Group $g$}\\
  \midrule
  \tbcode{def tetraback(x, xq, s, grad):}
    & \tbmath{\texttt{grad}
        =\partial\Lc/\partial\widehat{\Xv}_g}\\
  \tbcode{\tbind idx = argmax(abs(x), dim=-1)}
    & \tbmath{\texttt{idx}=j_g^*
        =\min\{i:|X_{g,i}|=M_g\}}\\
  \tbcode{\tbind dot = sum(grad * (xq - x), dim=-1)}
    & \tbmath{\texttt{dot}=\bigl\langle
        \partial\Lc/\partial\widehat{\Xv}_g,
        \widehat{\Xv}_g-\Xv_g\bigr\rangle}\\[4pt]
  \tbcode{\tbind delta = sign(gather(x, idx)) * dot / (4.5 * s)}
    & \tbmath{\texttt{delta}=\Delta G_{g,j_g^*}=
        \dfrac{\operatorname{sign}(X_{g,j_g^*})}{4.5S_g}
        \,\texttt{dot}}\\[6pt]
  \tbcode{\tbind return scatter\_add(grad, idx, delta)}
    & \tbmath{\dfrac{\partial\Lc}{\partial X_{g,j}}\approx
        \dfrac{\partial\Lc}{\partial\widehat X_{g,j}}
        +\Delta G_{g,j}}\\[3pt]
  \bottomrule
\end{tabular*}

\noindent
Both \tbcode{gather} and \tbcode{scatter\_add} operate along the last
dimension. An all-zero group passes the incoming gradient through
unchanged. We compute the inner product and add the correction in FP32
before casting the result back to the input precision.
\endgroup

\paragraph{Use in a linear layer.}
For $\Yv=\widehat{\Xv}\,\widehat{\Wv}^{\top}$, we compute
\[
  \frac{\partial\Lc}{\partial\widehat{\Xv}}
  =\frac{\partial\Lc}{\partial\Yv}\widehat{\Wv},
  \qquad
  \frac{\partial\Lc}{\partial\Wv}
  \approx
  \left(\frac{\partial\Lc}{\partial\Yv}\right)^{\top}
  \widehat{\Xv}.
\]
We apply \texttt{tetraback} group-wise to
$\partial\Lc/\partial\widehat{\Xv}$ to estimate
$\partial\Lc/\partial\Xv$.